\documentclass[10pt,twocolumn,letterpaper]{article}
\usepackage[pagenumbers]{cvpr}

\usepackage{cuted}
\usepackage{currfile}
\usepackage{caption}
\usepackage{float} %
\usepackage{fontawesome5}
\usepackage{twemojis}
\newcommand{\name}{GazeWAM\xspace}
\newcommand{\nogaze}{BaseWAM\xspace}  %
\newcommand{\narr}{TextWAM\xspace}    %
\newcommand{\sig}{$^*$}          %
\usepackage{colortbl}
\definecolor{hardbg}{gray}{0.90}
\newcolumntype{G}{>{\columncolor{hardbg}}c} %

\usepackage[breaklinks,hidelinks,pdfusetitle]{hyperref}
\hypersetup{pdfauthor={Dongze Wu, Lingni Ma, Yao Xie, Ali Behrooz, Conny Lu}}

\title{\texorpdfstring{\LARGE}{}GazeWAM: Intent-Aware Egocentric World Action Models}

\author{%
  \textbf{Dongze Wu}\textsuperscript{1,2}\thanks{Work done during an internship at Meta.}%
  \quad \textbf{Lingni Ma}\textsuperscript{1}%
  \quad \textbf{Yao Xie}\textsuperscript{2}%
  \quad \textbf{Ali Behrooz}\textsuperscript{1}%
  \quad \textbf{Conny Lu}\textsuperscript{1}\\[0.5em]
  {\small
    \textsuperscript{1}\,Meta
    \qquad
    \textsuperscript{2}\,Georgia Institute of Technology
  }\\[0.4em]
  {\small\bfseries\color{blue!65!black}%
    \href{https://gazewam.github.io/}{\faGlobe\enspace Project Page}%
    \qquad
    \href{https://github.com/facebookresearch/GazeWAM}{\faGithub\enspace Code}%
    \qquad
    \href{https://huggingface.co/facebook/GazeWAM}{\raisebox{-0.2ex}{\twemoji[height=1.15em]{1f917}}\enspace Model}%
  }%
}

\begin{document}
\setcounter{footnote}{1} %
\maketitle
\begin{strip}
\centering
\includegraphics[width=\linewidth]{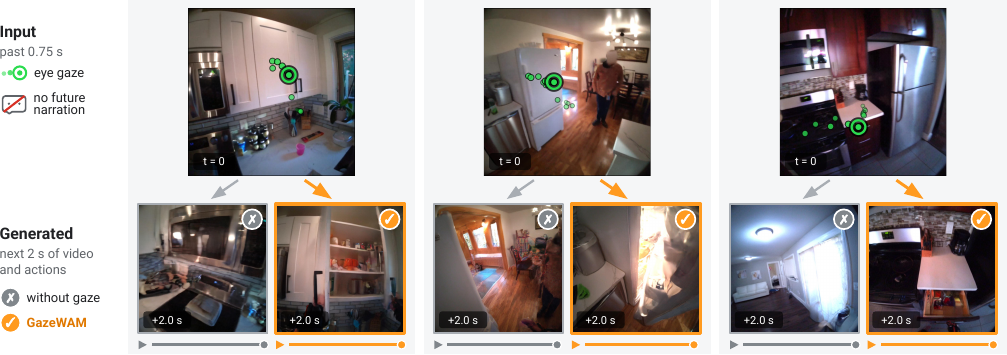}
\captionsetup{hypcap=false}
\captionof{figure}{\textbf{\name uses natural eye gaze as an intent cue to jointly forecast future egocentric video and head and wrist motion, without narrations of future actions.}
Given only the past 0.75\,s of egocentric video, head and wrist motion, and gaze (green), it generates the next 2\,s of video and motion.
In these examples, \name (orange, \checkmark) predicts an interaction with the object the wearer subsequently uses, while the no-gaze baseline \nogaze (gray, $\times$) does not. All examples come from unseen locations held out from our training split.}
\captionsetup{hypcap=true}
\label{fig:\currfilebase}%
\end{strip}

\begin{abstract}
Anticipating human actions can support proactive assistance from smart glasses and collaborative robots. Egocentric world action models (WAMs) jointly predict what a person will see and how they will move next. Without a stated goal, past video and motion can leave the upcoming interaction ambiguous. Wearers cannot be expected to state each upcoming action, but they usually look at an object before their hand reaches it. Yet egocentric WAMs have largely ignored gaze. We introduce \name, to our knowledge the first egocentric WAM that reads intent from natural gaze. From 0.75\,s of past video, head and wrist motion, and gaze, it generates the next 2\,s of video and motion. Gaze-centered crops provide semantic context through a frozen vision-language reasoner, while spatially grounded gaze tokens condition the generator. To test whether forecasts follow intent, we propose a decision-level evaluation at unseen Nymeria locations: it checks whether the predicted hand reaches the intended object, and whether it holds back from objects only looked at. Adding gaze raises correct reaches by 8.1 points when three or more other objects are closer to the hand, lowers false reaches, and makes generated motion and video more realistic. Seeing only the past, \name achieves target-reaching performance close to that of the same model given narrations of future actions.
\end{abstract}

\section{Introduction}
\label{sec:intro}

World action models trained on egocentric human video predict a person's near future: what they will see, and how their head and hands will move~\cite{nvidia2026cosmos3,xiu2025egotwin,wu2026p3wam}.
Such forecasts would allow smart-glasses assistants and collaborative robots to act proactively~\cite{engel2023aria,huang2016anticipatory}.
However, the recent past is often ambiguous: a person in a kitchen may next open the fridge, take a cup, or simply walk past.
Existing egocentric world action models resolve this ambiguity by conditioning on information about the future: an instruction, a goal, or future body motion~\cite{bai2025peva,xiu2025egotwin,wu2026p3wam}.
Such conditioning suits controllable generation, but a proactive assistant cannot rely on the wearer to state each upcoming action.
We instead forecast the intended future from past observations alone.

Gaze can reveal intent early without any words, and eye tracking is becoming increasingly common in smart glasses~\cite{engel2023aria,wu2026gazedit}.
People usually look at an object 0.5--1\,s before their hand reaches it~\cite{land1999roles,land2001what,johansson2001eyehand,belardinelli2024gaze}, and in kitchens they look at nearly every object before picking it up~\cite{perrett2025hdepic}.
In \cref{fig:teaser}, \name predicts the cabinet, refrigerator, and drawer interactions, while the model without gaze does not. Also, when several cabinets are in view, a narration such as ``\emph{opens a cabinet}'' does not specify which one, whereas gaze indicates the intended cabinet (\cref{fig:words}).
However, people also look at many things they never touch~\cite{jacob1991use,festor2022midas}: in Nymeria, a large in-the-wild dataset of daily activities~\cite{ma2024nymeria}, only a quarter of looks at objects lead to a touch. Gaze is thus a potential target cue, not a command.
\name learns from gaze and past observations whether the person will act, jointly forecasting future video and motion.

Outside world action models, gaze has been read as intent only in simpler settings: to command a robot to act on a known object~\cite{huang2016anticipatory,zuo2026gaze2act,tay2026gamma}, to teach robot policies where to act~\cite{li2026gazevla}, and to forecast body motion or the next touched object in labs or scanned rooms, with known objects or intent labels~\cite{zheng2022gimo,hu2024gazemotion,xu2025seeing,ma2026gaze2hoi}.
Everyday gaze is far less explicit: people look around as they walk, at objects from no predefined list, and few looks are commands.
Reading such gaze needs a model that sees what the person looks at and predicts how they will move.
A world action model already does both: it sees the scene in the past video and predicts the future video and motion together.
Yet no world action model uses gaze~\cite{ye2026dreamzero,nvidia2026cosmos3}, not even those trained on Nymeria, which records it~\cite{bai2025peva,xiu2025egotwin,pallotta2025egocontrol,gu2026e3c}.

We present \name, to our knowledge the first world action model that reads intent from natural gaze, built on Cosmos~3~\cite{nvidia2026cosmos3}.
From the last 0.75\,s of video, head and wrist motion, and gaze, it generates the next 2\,s of video and head and wrist motion, with no narration of the future.

Egocentric world action models are typically evaluated with video-quality metrics and pose prediction errors~\cite{bai2025peva,li2025egom2p,xiu2025egotwin}.
These scores cannot tell whether the model chose the intended object, or whether it should act.
We propose a decision-level evaluation on everyday Nymeria activities, at locations held out from training~\cite{ma2024nymeria}.
Look-then-touch positives test \emph{which} object the predicted hand reaches, even when other objects are closer.
Look-only negatives, where the person looks at an object but never touches it, test \emph{whether} the model holds back.
To our knowledge, no prior evaluation tests both decisions on predicted motion.
With gaze, correct reaches rise from 53.9\% to 61.9\% when three or more other objects are closer to the hand than the target, and false reaches drop from 14.7\% to 11.1\%.

Our contributions are:
\begin{itemize}
    \item To our knowledge, the first world action model that reads intent from natural gaze, imagining the intended future without instructions, goals, or future actions. Gaze crops show its frozen vision-language reasoner \emph{what} the person looks at, and gaze tokens show its generator \emph{where} it is.
    \item A decision-level evaluation at unseen locations: look-then-touch clips test \emph{which} object the predicted hand reaches, and look-only clips test \emph{whether} it holds back. It applies to any motion forecast that includes the hands.
    \item Gaze significantly improves every metric of the same model without gaze, from picking the right object to generating realistic motion and video. Without seeing the future, \name reaches the right object nearly as often as the same backbone given narrations of future actions.
\end{itemize}

\section{Related Work}
\label{sec:related}

\begin{figure*}[t]
\centering
\includegraphics[width=\linewidth]{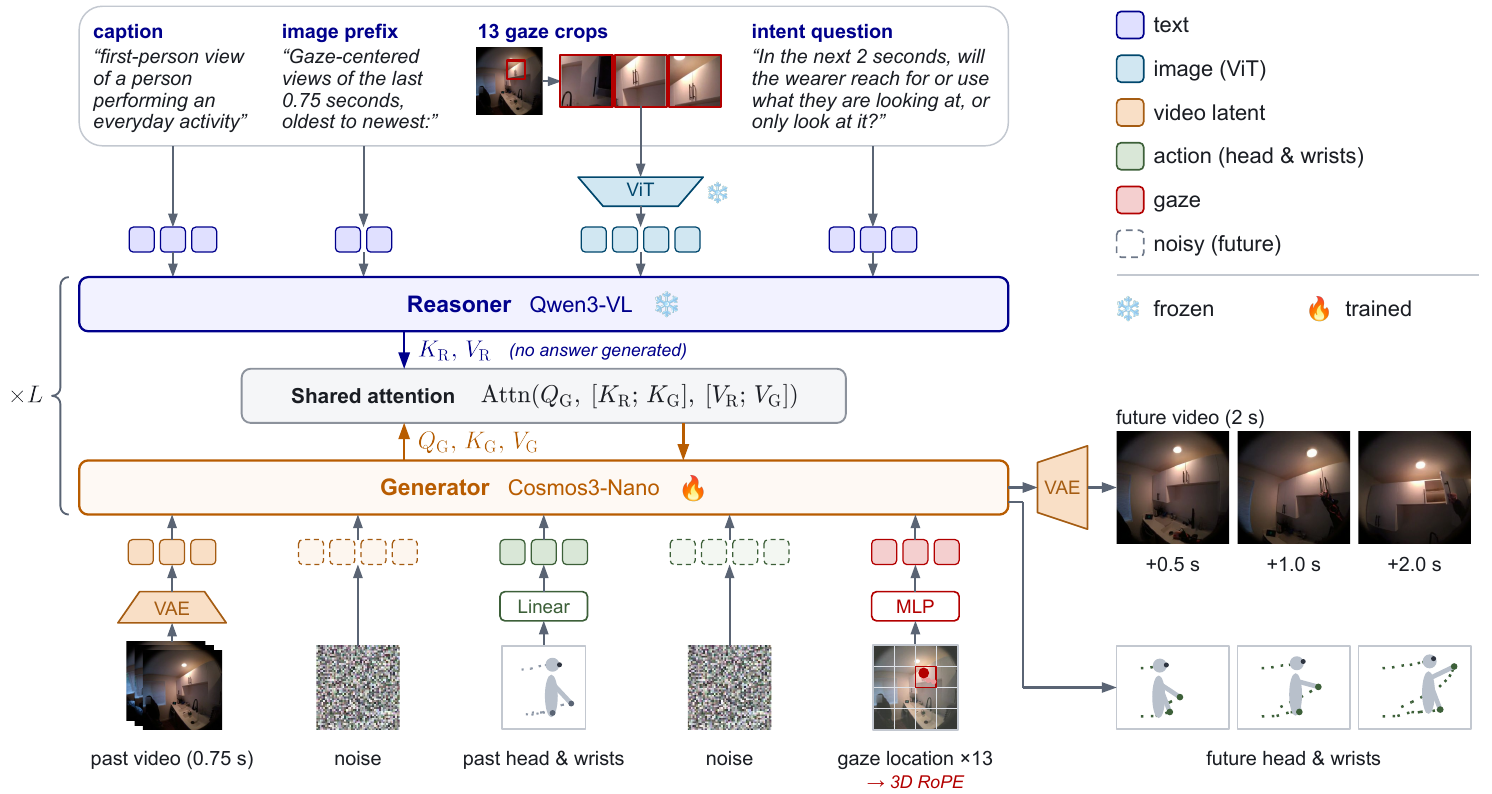}
\caption{\textbf{\name.} The frozen Cosmos~3 reasoner reads one image-text prompt: a fixed caption, an image prefix, 13 gaze-centered image crops, and the intent question. The generator denoises future video latents and head and wrist actions. At every layer, it reads the keys and values of the reasoner ($K_{\mathrm{R}}, V_{\mathrm{R}}$) through a shared attention. Gaze tokens carry the past gaze samples and take the 3D RoPE position of the gazed video patch. No input describes the future. $\times L$: repeated in every layer. R: reasoner; G: generator.}
\label{fig:method}
\end{figure*}

\textbf{World action models.}
World action models (WAMs) predict future observations and actions together~\cite{zhu2025uwm,li2025uva}, usually built on a video generator~\cite{ye2026dreamzero,kim2026cosmospolicy,liao2025genie,liang2025videopolicy,nvidia2025cosmospredict25} or a vision-language model~\cite{cen2025worldvla,nvidia2026cosmos3}.
In robotics, WAMs act as policies: predicting the future video improves their actions~\cite{li2025uva,kim2026cosmospolicy,liang2025videopolicy,park2026watch}, and human egocentric video supplies large-scale training data~\cite{kareer2024egomimic,liu2025egozero,qiu2025hat,yang2025egovla,zheng2026egoscale,li2026egowam}.
A user gives the task as an instruction~\cite{ye2026dreamzero}, a sketch or a mask~\cite{sundaresan2024rtsketch,yu2026maskwam}, a target box with an operation token~\cite{jiang2026arwam}, a pointing gesture~\cite{wang2024thisthat,liu2026give}, or a goal image~\cite{bar2025nwm}.
Human egocentric WAMs instead predict what a person will see and how they will move~\cite{xiu2025egotwin,wu2026p3wam,nvidia2026cosmos3}.
Related controllable generators render video conditioned on future motion or hand controls~\cite{akkerman2024interdyn,bai2025peva,geng2024motionprompting,gu2026e3c,pallotta2025egocontrol,sudhakar2024coshand,tu2025playerone,xie2026generatedreality}, while goal-directed egocentric methods follow task instructions or visual goals~\cite{shen2026egoforge,wu2026p3wam,xiu2025egotwin}.
PEVA notes that it lacks task-intent conditioning~\cite{bai2025peva}.
Many of these models train on Aria recordings, which include gaze~\cite{engel2023aria,ma2024nymeria}, but do not use it~\cite{bai2025peva,xiu2025egotwin,kareer2024egomimic,li2026egowam}.
To our knowledge, \name is the first WAM that infers intent from gaze instead of being told it.

\textbf{Gaze as intent for robots and assistants.}
Outside world action models, gaze is used in three ways~\cite{belardinelli2024gaze}.
First, people use gaze to point.
A user looks at an object to make a robot act on it~\cite{shafti2019gaze,zuo2026gaze2act,tay2026gamma,lai2025famhri}, and smart glasses use gaze to tell a multimodal LLM which object the user means~\cite{konrad2024gazegpt} or where in the video to look~\cite{rekimoto2025gazellm}.
These robot systems assume a still user and a few objects known in advance from markers, object models, or a detector.
Each look is a deliberate command, often confirmed by speech or a long fixation, and Gaze2Act lists drifting, exploratory gaze as a limitation~\cite{zuo2026gaze2act}.
Second, gaze helps a robot anticipate requests in a fixed task.
It predicts which item on a table a customer will ask for, so the robot can fetch it early~\cite{huang2015using,huang2016anticipatory}, and helps a language model guess which object a user at a desk needs~\cite{zhang2025mindeye}.
The answer is one of a few known items, and few works test looks that lead to no action~\cite{festor2022midas,zhang2025mindeye}.
Third, gaze is only a training signal: robots learn from recorded gaze where to look or act~\cite{li2026gazevla,zhou2026gazeprompts,chuang2025giava,pani2026gazereg}, and HEAD uses it to label navigation goals~\cite{chen2025head}. In contrast, \name tackles a much harder problem.
It reads the natural gaze of a person walking in the wild, with no list of objects, and is tested only in entirely unseen locations.

\textbf{Gaze in human motion forecasting.}
Gaze also helps forecast body motion, hand motion, and navigation~\cite{zheng2022gimo,kratzer2021mogaze,hu2024gazemotion,yan2023gazemodiff,lou2024sif3d,jia2025visuomotor,he2025gazehand,qiu2025egocognav}, and synthesize hand-object interaction~\cite{tian2024gazehoi}.
Most of these methods are tested only in labs or pre-scanned rooms, so it is unclear whether they work in new places.
Some methods use supplied scene point clouds~\cite{lou2024sif3d,zheng2022gimo} or object geometry~\cite{he2025gazehand,hu2024hoimotion,tian2024gazehoi,xu2025seeing}, and their outputs do not include future egocentric video.
When scored by average pose error, head direction alone recovers much of the benefit of gaze~\cite{hu2024gazemotion,hu2024hoimotion}.
The closest work predicts which object a person will touch, but only in two rooms that also appear in training, with all 3D boxes and labels given~\cite{xu2025seeing}.
The concurrent Gaze2HOI forecasts 3D hand-object motion with a gaze-aware VLM, but in a lab with 33 known objects, their point clouds, and hand-labeled intentions~\cite{ma2026gaze2hoi}.
Other works use gaze differently: to select training clips~\cite{hatano2025prime}, to help multimodal LLMs answer questions or write narrations~\cite{peng2025egogazevqa,materia2026gaze,yan2023voila,chang2025gazeinterpreter}, or in video models as a training signal~\cite{li2025causalvidsyn} or a prediction target~\cite{li2025egom2p}. In contrast, \name works at unseen locations with new objects, without object or intent labels.
From past video, motion, and gaze, it imagines the intended future video and motion, and can hold back when the person only looks.

\textbf{Evaluating world models beyond pixels.}
World action models are usually scored by visual fidelity, motion error, or VLM judges~\cite{xiu2025egotwin,li2025egom2p,wu2026p3wam}, and PEVA uses image similarity as a proxy objective~\cite{bai2025peva}. Yet visual quality alone does not guarantee task success~\cite{zhang2025worldinworld}: a future can look real and have a small pose error while the hand reaches for the wrong object.
Our decision-level evaluation (\cref{sec:eval}) instead checks whether the predicted hand reaches the intended object, even when other objects are closer, and whether it holds back when the person only looks. All test clips come from everyday activities at locations unseen in training.

\section{Method}
\label{sec:method}

\name uses natural gaze as an intent cue, with no narration of the future.
From 0.75\,s of past egocentric video, head and wrist motion, and gaze, it generates the next 2\,s of video and head and wrist motion (\cref{fig:method}).
It builds on Cosmos~3~\cite{nvidia2026cosmos3}, and both of its towers read gaze in complementary ways: the reasoner sees \emph{what} the person looks at, and the generator sees \emph{where} it is in the frames.

\subsection{Problem Formulation}
\label{sec:task}
A clip has $N{=}45$ frames at 16\,fps: $P{=}13$ past frames ($-0.75$ to 0\,s) and 32 future frames (next 2\,s).
For each frame $t$, we have the $480{\times}480$ egocentric image $I_t$ (resized from the native $1408{\times}1408$ image $\bar{I}_t$) and the gaze point $\mathbf{g}_t = (g^x_t, g^y_t) \in [0,1]^2$ in normalized image coordinates, obtained by projecting the gaze ray of the glasses' eye tracker into the frame. Let $\mathbf{T}^{\mathrm{h}}_t, \mathbf{T}^{\mathrm{l}}_t, \mathbf{T}^{\mathrm{r}}_t \in SE(3)$ be the 3D poses of the head and the two wrists in a fixed frame, from the Nymeria motion-capture suit~\cite{ma2024nymeria}.
The action from frame $t$ to $t{+}1$ is
\begin{equation}
\mathbf{a}_t = \big((\mathbf{T}^{\mathrm{h}}_t)^{-1}\mathbf{T}^{\mathrm{h}}_{t+1},\;
(\mathbf{T}^{\mathrm{h}}_{t+1})^{-1}\mathbf{T}^{\mathrm{l}}_{t+1},\;
(\mathbf{T}^{\mathrm{h}}_{t+1})^{-1}\mathbf{T}^{\mathrm{r}}_{t+1}\big).
\label{eq:action}
\end{equation}
The first term describes the head motion from $t$ to $t+1$. The other two describe the wrist poses at $t+1$, relative to the head at the same frame.
Each pose is represented by its 3D translation and the continuous 6D rotation representation~\cite{zhou2018continuity}, so $\mathbf{a}_t \in \mathbb{R}^{27}$.
We use the head and wrists rather than the full body: glasses and wristbands capture them far more easily than a body suit, and they show what daily assistance needs: where the person goes and which object the hand reaches. Cosmos~3 likewise describes egocentric actions by head and wrist poses~\cite{nvidia2026cosmos3}.
Our \name models
\begin{equation}
p_\theta\big(I_{P+1:N},\, \mathbf{a}_{P:N-1} \,\big|\, I_{1:P},\, \mathbf{a}_{1:P-1},\, \mathbf{g}_{1:P}\big).
\label{eq:task}
\end{equation}
Its first predicted action $\mathbf{a}_P$ leads into the first future frame. The model also sees a fixed caption and question, shared by all clips. It never sees narrations of future actions.

\subsection{Preliminaries: Cosmos 3}
\label{sec:prelim}
\textbf{Rectified flow.}
Cosmos~3 predicts the future with rectified flow~\cite{liu2022rectified,lipman2022flowmatching}.
Let $\mathbf{x}_0 = (\mathbf{x}^{\mathrm{v}}_0, \mathbf{x}^{\mathrm{a}}_0)$ be the clean future video latents and actions, and $\mathbf{c}$ the clean context, such as the past video and actions.
During training, $\mathbf{x}_0$ is mixed with Gaussian noise $\boldsymbol{\epsilon}$ at a level $\sigma \in [0,1]$, and a network $u_\theta$ regresses the velocity from data to noise:
\begin{equation}
\mathbf{x}_\sigma = \sigma\boldsymbol{\epsilon} + (1-\sigma)\,\mathbf{x}_0, \qquad
u_\theta(\mathbf{x}_\sigma, \sigma, \mathbf{c}) \approx \boldsymbol{\epsilon} - \mathbf{x}_0.
\label{eq:flow}
\end{equation}
At inference, the model starts from noise ($\sigma{=}1$) and integrates $u_\theta$ to $\sigma{=}0$, generating the future video and actions.

\textbf{Tokens.}
A Wan2.2 VAE $\mathcal{E}$~\cite{wan2025} encodes the 45 frames into $N'{=}12$ latent frames: $P'{=}4$ for the past and 8 for the future. Linear layers with weights $\mathbf{W}$ and biases $\mathbf{b}$ project each $2{\times}2$ latent patch into a video token $\mathbf{v}$ and each action into an action token $\mathbf{z}^{\mathrm{a}}_t$:
\begin{equation}
\mathbf{v} = \mathbf{W}_{\mathrm{v}}\,\mathrm{Patchify}\big(\mathcal{E}(I_{1:N})\big) + \mathbf{b}_{\mathrm{v}}, \
\mathbf{z}^{\mathrm{a}}_t = \mathbf{W}_{\mathrm{a}}\mathbf{a}_t + \mathbf{b}_{\mathrm{a}},
\label{eq:tokens}
\end{equation}
where $\mathbf{v}_{\tau,h,w}$ is the token of patch $(h,w)$ at latent frame $\tau$. The VAE maps each $480{\times}480$ frame to a $30{\times}30$ latent grid, so the $2{\times}2$ patches form an $H'{\times}W'{=}15{\times}15$ grid.

\textbf{Two towers and shared attention.}
Cosmos3-Nano is a mixture of transformers with two equally deep towers: a Qwen3-VL reasoner ($\mathrm{R}$)~\cite{bai2025qwen3vl} and a generator ($\mathrm{G}$).
The reasoner is initialized from Qwen3-VL-8B and further trained in Cosmos~3.
The generator takes one sequence that concatenates clean past tokens and noisy future tokens (marked by $\tilde{\cdot}$), for both video and actions:
\begin{equation}
\mathbf{S}_{\mathrm{G}} = \big[\mathbf{v}_{1:P'},\; \tilde{\mathbf{v}}_{P'+1:N'},\; \mathbf{z}^{\mathrm{a}}_{1:P-1},\; \tilde{\mathbf{z}}^{\mathrm{a}}_{P:N-1}\big].
\label{eq:seqg}
\end{equation}
Each tower uses its own weights for queries, keys, and values ($\mathbf{Q}, \mathbf{K}, \mathbf{V}$).
The towers interact only through a shared attention at every layer, with outputs $\mathbf{O}$:
\begin{equation}
\begin{aligned}
\mathbf{O}_{\mathrm{R}} &= \mathrm{Attn}_{\mathrm{causal}}\big(\mathbf{Q}_{\mathrm{R}}, \mathbf{K}_{\mathrm{R}}, \mathbf{V}_{\mathrm{R}}\big),\\
\mathbf{O}_{\mathrm{G}} &= \mathrm{Attn}_{\mathrm{full}}\big(\mathbf{Q}_{\mathrm{G}}, [\mathbf{K}_{\mathrm{R}}; \mathbf{K}_{\mathrm{G}}], [\mathbf{V}_{\mathrm{R}}; \mathbf{V}_{\mathrm{G}}]\big).
\end{aligned}
\label{eq:attn}
\end{equation}
$\mathrm{Attn}_{\mathrm{causal}}$ lets a reasoner token see only earlier reasoner tokens; $\mathrm{Attn}_{\mathrm{full}}$ lets a generator token see all tokens.
Queries and keys are rotated by 3D RoPE~\cite{su2021roformer,wang2024qwen2vl} with positions
\begin{equation}
\mathrm{pos}(\mathbf{v}_{\tau,h,w}) = (\tau, h, w), \qquad
\mathrm{pos}(\mathbf{z}^{\mathrm{a}}_t) = (\tau_t, 0, 0),
\label{eq:rope}
\end{equation}
where $\tau_t$ is the time of frame $t$ in latent-frame units (one latent frame spans four video frames). Since action tokens have no grid location, their spatial indices are zero.

\subsection{Reasoner: Semantic Gaze Conditioning}
\label{sec:reasoner}
In the original Cosmos~3, the reasoner reads only text during generation~\cite{nvidia2026cosmos3}. To let it recognize what is looked at, such as a cabinet or a sink, and infer whether the person may act on it, we show it the gazed content. For each past frame, we take a square crop $\mathrm{Crop}(\bar{I}_t, \mathbf{g}_t)$ centered at the gaze point, spanning $30^\circ$ of the camera's $110^\circ$ field of view, and resize it to $256{\times}256$. The crop pathway provides localized visual-semantic conditioning. Following the input format of Qwen3-VL~\cite{bai2025qwen3vl}, the reasoner reads one interleaved image-text sequence $\mathbf{S}_{\mathrm{R}}$ (\cref{fig:method}, top):
\begin{equation}
\small
\mathbf{S}_{\mathrm{R}} = \big[\boldsymbol{\ell}^{\mathrm{cap}},\; \boldsymbol{\ell}^{\mathrm{pre}},\; \mathbf{r}_1, \dots, \mathbf{r}_P,\; \boldsymbol{\ell}^{\mathrm{q}}\big], \
\mathbf{r}_t = \mathrm{ViT}\big(\mathrm{Crop}(\bar{I}_t, \mathbf{g}_t)\big),
\label{eq:seqr}
\end{equation}
where $\boldsymbol{\ell}^{\mathrm{cap}}$ is the fixed caption, $\boldsymbol{\ell}^{\mathrm{pre}}$ tells the reasoner that the crops run from oldest to newest, and each $\mathbf{r}_t$ has 64 tokens.
The question $\boldsymbol{\ell}^{\mathrm{q}}$ asks whether the person will act on what they look at: ``\emph{In the next 2 seconds, will the wearer reach for or use what they are looking at, or only look at it?}''
The frozen reasoner does not generate an answer.
Instead, the generator reads all of its keys and values through \cref{eq:attn}.
This pathway adds no parameters.

\subsection{Generator: Spatially Grounded Gaze Tokens}
\label{sec:gazetok}
The crops show what is looked at, but not where it is. We also give the gaze to the generator directly as tokens.
\begin{equation}
\mathbf{z}^{\mathrm{g}}_t = \mathrm{MLP}(\mathbf{m}_t) + \mathbf{e}_{\mathrm{gaze}}, \
\mathbf{S}_{\mathrm{G}} \leftarrow \big[\mathbf{S}_{\mathrm{G}},\; \mathbf{z}^{\mathrm{g}}_{1:P}\big],
\label{eq:gazetok}
\end{equation}
where $\mathbf{m}_t$ holds $\mathbf{g}_t$ with its velocity, timing, and validity, and $\mathbf{e}_{\mathrm{gaze}}$ is a learned modality embedding.
Gaze tokens use the same 3D RoPE as the video tokens (\cref{eq:rope}), giving gaze and video a shared space-time reference. Attention can thus relate each gaze token to the patch it lands on.
Let $(h_t, w_t)$ index the patch that contains $\mathbf{g}_t$ in the latent frame holding frame $t$.
The gaze token of frame $t$ takes this patch and the time of frame $t$:
\begin{equation}
\mathrm{pos}(\mathbf{z}^{\mathrm{g}}_t) = (\tau_t, h_t, w_t).
\label{eq:gazepos}
\end{equation}
We zero-initialize the last MLP layer and $\mathbf{e}_{\mathrm{gaze}}$, so gaze tokens start at zero and their influence grows during training. The two pathways are complementary (\cref{sec:ablation}).

\subsection{Learning When to Act}
\label{sec:when}
People look at many things they never touch (\cref{sec:intro}), so \name must decide from gaze and body whether a look will turn into an action.
To learn this, the generator needs looks that lead to a touch and looks that do not, while still seeing natural behavior.
\textit{Look-then-touch} clips show gaze leading the hand to the gazed object.
\textit{Look-only} clips show a person looking at a reachable object without touching it within 2\,s.
Random clips show everyday behavior, such as walking or looking around.
They form the largest share, so \name still models everyday motion and does not expect a touch in every clip. \cref{sec:data} gives the definitions.

\subsection{Training and Inference}
\label{sec:train}
We initialize from Cosmos3-Nano and follow its official action post-training setup~\cite{nvidia2026cosmos3}.
The reasoner and its ViT stay frozen, and the generator and the gaze modules minimize
\begin{equation}
\mathcal{L} = \mathbb{E}_{\sigma,\boldsymbol{\epsilon}}\big[\|u^{\mathrm{v}}_\theta - (\boldsymbol{\epsilon}^{\mathrm{v}} - \mathbf{x}^{\mathrm{v}}_0)\|^2 + \lambda\,\|u^{\mathrm{a}}_\theta - (\boldsymbol{\epsilon}^{\mathrm{a}} - \mathbf{x}^{\mathrm{a}}_0)\|^2\big],
\label{eq:loss}
\end{equation}
where the superscripts $\mathrm{v}$ and $\mathrm{a}$ denote the video and action parts.
Following Cosmos~3, both terms share one noise level $\sigma$ per clip and have equal weights ($\lambda{=}1$).
Here, $\mathbf{c}$ denotes all conditioning inputs: the past video and action tokens, the gaze tokens, and the reasoner sequence $\mathbf{S}_{\mathrm{R}}$.
We append the gaze direction of each future frame to $\mathbf{x}^{\mathrm{a}}_0$ as an auxiliary target, which the model without gaze input (\nogaze, \cref{sec:baselines}) predicts as well.
At inference, we use the EMA weights and integrate the learned velocity from $\sigma{=}1$ to $0$ with UniPC~\cite{zhao2023unipc} in 35 steps.

\section{Experiments}
\label{sec:exp}

\textbf{Reproducibility.}
We use the public Nymeria dataset~\cite{ma2024nymeria} with 3D object
annotations from NymeriaPlus~\cite{detone2026nymeriaplus}.
See the \href{https://gazewam.github.io/}{\textcolor{blue!65!black}{project~page}}
for our code, data splits, and trained
\name checkpoints on Hugging Face.

\begin{table*}[t]
\centering
\footnotesize
\setlength{\tabcolsep}{3.8pt}
\resizebox{\textwidth}{!}{%
\begin{tabular}{lcccGccGcGcccc}
\toprule
 & & \multicolumn{3}{c}{R\&C@25 (\%) $\uparrow$} & False reach & \multicolumn{2}{c}{Wrist--target (cm) $\downarrow$} & \multicolumn{2}{c}{Endpoint error (cm) $\downarrow$} & \multicolumn{2}{c}{Motion, all $\downarrow$} & \multicolumn{2}{c}{Video, all $\downarrow$} \\
\cmidrule(lr){3-5} \cmidrule(lr){7-8} \cmidrule(lr){9-10} \cmidrule(lr){11-12} \cmidrule(lr){13-14}
Method & Gaze & All & $\geq$1 & $\geq$3 & (\%) $\downarrow$ & All & $\geq$3 & All & $\geq$3 & FID & ES & FVD & FID \\
\midrule
GazeMotion~\cite{hu2024gazemotion} &  & 52.4 & 46.1 & 41.4 & 5.6 & 22.9 & 28.8 & 33.0 & 37.3 & 99.6 & 26.2 & -- & -- \\
 & \checkmark & 54.3 & 48.0 & 42.7 & \textbf{5.4} & 22.1 & 27.6 & 32.7 & 37.3 & 95.8 & 25.7 & -- & -- \\
UniEgoMotion~\cite{patel2025uniegomotion} &  & 59.2 & 51.9 & 46.0 & 12.1 & 18.3 & 23.7 & 43.0 & 47.2 & 36.0 & 23.2 & -- & -- \\
 & \checkmark & 61.6 & 54.6 & 50.1 & 12.9 & 17.0 & 21.4 & 40.4 & 43.8 & 32.4 & 23.1 & -- & -- \\
$\pi_{0.5}$~\cite{intelligence2025pi05} &  & 59.3 & 52.5 & 46.2 & 10.0 & 19.6 & 24.0 & 34.1 & 36.8 & 57.1 & 27.6 & -- & -- \\
 & \checkmark & 59.4 & 51.5 & 47.5 & 8.9 & 19.9 & 24.7 & 34.7 & 37.6 & 56.7 & 27.7 & -- & -- \\
STAformer$^\ddagger$~\cite{murlabadia2024staformer} &  & 42.4 & 41.8 & 35.2 & 15.1 & -- & -- & -- & -- & -- & -- & -- & -- \\
 & \checkmark & 43.5 & 42.8 & 39.2 & 13.8 & -- & -- & -- & -- & -- & -- & -- & -- \\
VLM reasoner$^\ddagger$~\cite{nvidia2026cosmos3} &  & 49.9 & 40.6 & 28.4 & 43.5 & -- & -- & -- & -- & -- & -- & -- & -- \\
 & \checkmark & 53.3 & 44.2 & 35.5 & 45.8 & -- & -- & -- & -- & -- & -- & -- & -- \\
\midrule
\nogaze &  & 66.1 & 58.3 & 53.9 & 14.7 & 16.7 & 21.6 & 33.1 & 35.3 & 27.2 & 17.4 & 78.4 & 9.3 \\
\name (ours) & \checkmark & \textbf{70.5} & \textbf{64.9} & \textbf{61.9} & 11.1 & \textbf{15.5} & \textbf{18.9} & \textbf{30.8} & \textbf{31.6} & \textbf{23.1} & \textbf{16.4} & \textbf{73.1} & \textbf{8.4} \\
\quad vs.\ \nogaze &  & \textbf{\boldmath+4.4}\sig & \textbf{\boldmath+6.6}\sig & \textbf{\boldmath+8.1}\sig & \textbf{\boldmath$-$3.5}\sig & \textbf{\boldmath$-$1.2}\sig & \textbf{\boldmath$-$2.7}\sig & \textbf{\boldmath$-$2.3}\sig & \textbf{\boldmath$-$3.7}\sig & \textbf{\boldmath$-$4.1}\sig & \textbf{\boldmath$-$0.9}\sig & \textbf{\boldmath$-$5.3}\sig & \textbf{\boldmath$-$0.9}\sig \\
 &  &  &  &  &  & \textbf{\boldmath($-$6.9\%)} & \textbf{\boldmath($-$12.5\%)} & \textbf{\boldmath($-$6.9\%)} & \textbf{\boldmath($-$10.5\%)} & \textbf{\boldmath($-$15.2\%)} & \textbf{\boldmath($-$5.3\%)} & \textbf{\boldmath($-$6.7\%)} & \textbf{\boldmath($-$9.6\%)} \\
\bottomrule
\end{tabular}%
}
\caption{\textbf{Main results.} \name improves target-reaching performance and motion/video realism over \nogaze. R\&C@25 (positives) and false reach (516 look-only clips) are defined in \cref{sec:eval}. $\geq$$k$: positives with at least $k$ other candidates closer to the hand than the target. Motion: FID ($\times$100) and energy score (ES, cm); video: FVD and frame FID (\cref{app:gen}). $^\ddagger$Picks a target object or none, not a trajectory. \nogaze, \name, $\pi_{0.5}$: mean of five samples per clip. Differences are computed before rounding; $^*$: 95\% CI excludes zero.}
\label{tab:main}
\end{table*}

\subsection{Data}
\label{sec:data}
\textbf{Dataset.}
Our decision-level evaluations need gaze, wrist trajectories, and 3D object boxes in the same recordings, from many locations to test on unseen ones. Nymeria~\cite{ma2024nymeria}, the largest in-the-wild human motion dataset, meets all these with the 3D boxes of NymeriaPlus~\cite{detone2026nymeriaplus}: 300 hours of daily activities at 50 locations, recorded with Aria glasses, wristbands, and full-body motion capture.
We use the boxes to select clips and to score forecasts.
We train on 383 single-person sequences from 31 locations (97.8\,h) and test on 79 from 8 held-out locations (20.3\,h), so no test scene or object is seen in training (\cref{app:impl}). All methods share this split.
This is much harder than testing in rooms seen in training or with known objects, as the closest gaze-based works do~\cite{xu2025seeing,ma2026gaze2hoi}. Among other datasets, Ego4D and EgoExo-4D lack the 3D boxes~\cite{grauman2022ego4d,grauman2024egoexo4d}, and those with 3D objects and gaze cover only a lab or a few rooms~\cite{kratzer2021mogaze,pan2023adt,banerjee2025hot3d,perrett2025hdepic}.

\textbf{Test clips.} \textit{\textbf{Positives}} are 1,245 look-then-touch events: the person looks at the target, for at least a third of the past 0.75\,s, and a recorded wristband touches its 3D box 0.5--2\,s later. Both hands start away from the target, so the touch is a new action (\cref{app:eval}). In \textit{\textbf{hard positives}}, at least one (736) or at least three (273) other candidates are closer to the hand than the target, so following the motion alone might pick the wrong one.
\textit{\textbf{Look-only}} clips (516) are the negatives: the person looks at a reachable object but does not touch it within 2\,s; touching another object is allowed.
\textit{\textbf{Ordinary}} clips (2,048) are random test clips without either event; they check that gaze does not hurt everyday prediction.

\subsection{Evaluation}
\label{sec:eval}
Robot policies are judged by their success rate~\cite{intelligence2025pi05,kim2026cosmospolicy}, but forecasts of human motion are usually judged by pose errors and realism (\cref{sec:related}).
Neither tells which object the hand goes to, if any, and pose errors even penalize valid futures: the same interaction can start earlier, follow another path, or use the other hand.
Therefore, we propose a decision-level evaluation, which scores this choice as a success rate.

\textbf{Decision-Level Evaluation.}
We score the decision itself: which object the hand goes to, if any.
\emph{Reach~\&~choose} (R\&C@25) counts a positive as correct when a predicted wrist gets within 25\,cm of the target's 3D box in 0.5--2\,s (reach), and the target is the candidate the wrists get closest to (choose).
\emph{False reach} is the percentage of look-only clips in which a predicted wrist comes within 25\,cm of the looked-at object in the same window, with no choose condition.
On the recorded motion, the reach test finds 98\% of real touches and flags only 2.1\% of look-only clips (\cref{app:eval}). The scores use the predicted wrists and the 3D boxes, so they apply to any motion forecast that includes the hands.

\textbf{Motion accuracy.}
We also report the closest distance from a predicted wrist to the target box over 0.5--2\,s and the horizontal error of the head position at 2\,s.

\textbf{Generative metrics.}
On positives, the energy score~\cite{gneiting2007strictly} compares each clip's sampled head and wrist motion with the recorded interaction.
As a proper scoring rule, it rewards the true spread of futures rather than their average.
Fr\'echet distances test whether the imagined futures, taken together, look like real interactions: motion FID~\cite{xiu2025egotwin} for head and wrist trajectories, FVD~\cite{unterthiner2019fvd} for whole video clips, and frame FID~\cite{heusel2017gans} for single frames (\cref{app:gen}).

\subsection{Implementation}
\label{sec:setup}
We initialize from Cosmos3-Nano~\cite{nvidia2026cosmos3} and follow its official post-training setup, with the learning rate scaled to our batch size; \cref{app:impl} gives full details. We train for 10k steps with a batch of 1,024 clips on 16 H100 GPUs, about 36 epochs over the random training clips. Each batch mixes random, look-then-touch, and look-only clips in a 7:4:5 ratio (\cref{sec:when}).
Stochastic models are scored on several sampled futures per clip, and deterministic ones on one sample per trained model. All Cosmos~3 models and $\pi_{0.5}$ draw five samples per clip with the same seeds; the other baselines follow \cref{app:baselines_train}. Per-clip metrics are averaged over each clip's samples and then over all clips, and distribution metrics follow \cref{app:gen}.
$^*$ marks differences whose 95\% paired-bootstrap interval over test sequences excludes zero.

\subsection{Baselines}
\label{sec:baselines}
\textbf{Same backbone and ablations.}
\nogaze is our model without the gaze input.
\narr has no gaze either; instead, it reads a narration of each clip's future (\cref{sec:words}).
For ablations, we train four variants that feed gaze in other ways, with the same data and recipe (\cref{sec:ablation}).
\emph{Gaze as actions} appends past gaze to the past actions, and the action layer projects both into tokens.
\emph{Gaze tokens only} keeps the generator gaze tokens of \name but gives the reasoner no gaze crops.
\emph{Reasoner crops} lets the frozen reasoner read the gaze crops without gaze tokens, and \emph{+\,heatmap} also adds a gaze heatmap to the context video tokens.

\textbf{External methods.}
We retrain four public methods on our data with their official code and query one frozen model, each with and without gaze.
Three of them predict the future head and wrists.
GazeMotion~\cite{hu2024gazemotion} forecasts body joints from past joints and gaze.
UniEgoMotion~\cite{patel2025uniegomotion} is a motion diffusion model conditioned on image features; we also give it the past head and wrists, and add our gaze crops as extra tokens. $\pi_{0.5}$~\cite{intelligence2025pi05}, a vision-language-action model, is fine-tuned from its released weights to predict these poses from three context frames and the current pose; with gaze, its state holds the 13 context gaze points.
The other two only predict the target object.
For STAformer~\cite{murlabadia2024staformer}, a state-of-the-art method for short-term object interaction anticipation on Ego4D~\cite{grauman2022ego4d}, we add gaze heatmaps to its image features.
The VLM reasoner of Cosmos~3 sees context frames and names the object the person will touch, if any, with or without a drawn gaze point. Most egocentric WAMs~\cite{xiu2025egotwin,wu2026p3wam} are conditioned on language, so as a reference we also run \narr, which reads a narration of future actions.

\begin{figure*}[h!]
\centering
\includegraphics[width=\linewidth]{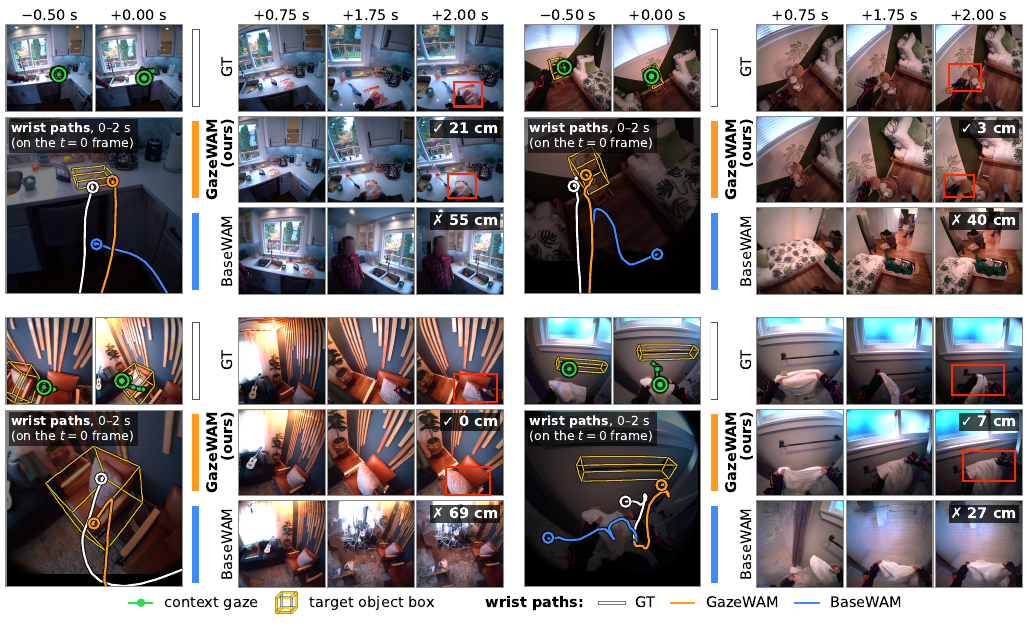}
\caption{\textbf{Gaze reveals which object the person will act on.} Left: past frames with the gaze (green) and target (yellow); below, future wrist paths drawn on the $t{=}0$ frame. Right: recorded future (GT) and one sample per model (same noise). Badges: wrist--target distance; \checkmark/$\times$: R\&C@25 success/failure; red boxes: contact. \name follows the gaze to the target; \nogaze turns elsewhere. More in \cref{app:qual}.}
\label{fig:qual}
\end{figure*}

\subsection{Main Results}
\label{sec:main}
\textbf{Gaze improves every metric, most where intent is hardest to guess.}
Every gain over \nogaze in \cref{tab:main} is significant. At unseen locations, when three or more objects are closer to the hand than the target, \name reaches the intended object in 61.9\% of clips, compared with 53.9\% for \nogaze (+8.1). Gaze improves every group: +6.6 with at least one closer object and +4.4 over all positives. The gain holds for any reach distance from 15 to 30\,cm (\cref{tab:thresh}) and on reaches picked without using gaze (\cref{app:natreach}), and is largest for small targets (\cref{tab:size}).
In the hardest clips, the wrist also comes 2.7\,cm closer to the target ($-$12.5\%), and the head endpoint error is 3.7\,cm less ($-$10.5\%). Such clips make up 22\% of test interactions (\cref{fig:qual}).

\textbf{Looking is not reaching.}
A natural concern is that gaze makes the model reach for whatever the person looks at.
It does not: on look-only clips, \name reaches the looked-at object in 11.1\% of clips, fewer than \nogaze (14.7\%). When the person touches nothing, it more often predicts no touch, and when they touch another object instead, it more often reaches the object they actually touch (\cref{app:lookonly}).
A rule that always reaches for the candidate looked at longest would pick the target in 97.2\% of positives, but would also reach in 94.2\% of look-only clips (\cref{app:lookonly}). \name avoids this mainly through the reasoner pathway: gaze tokens alone barely change false reaches, while adding the gaze crops lowers them (\cref{sec:ablation}).

\textbf{Generative metrics.}
Gaze also makes the generated motion and video more realistic. On positives, motion FID drops by 15\% and the energy score by 5\%, and \name is closest to real motion among all methods (\cref{tab:main,app:gen}).
The video also improves (FVD $-$7\%, frame FID $-$10\%); all four changes are significant, and per-frame metrics improve too (\cref{app:std}).
On ordinary clips, where gaze rarely signals a new action, per-frame errors stay unchanged, but the generated video is still more realistic (FVD $-$6\%, frame FID $-$7\%, both significant; see \cref{tab:gen}). 

\textbf{Other methods.}
Gaze gives most external methods a small gain, but all stay below \nogaze.
GazeMotion predicts one deterministic, averaged future, and it reaches less often, both correctly and falsely.
UniEgoMotion sees almost the same inputs as \name and still trails by 11.8 points at $\geq$3.
Adding gaze to the state of $\pi_{0.5}$ changes little. Target-only methods do worse: STAformer picks the target in 43.5\% of positives (\name: 70.5\%), and the VLM reasoner picks the looked-at object in 45.8\% of look-only clips, so the VLM alone does not explain our gain.

\subsection{Gaze versus Future Narration}
\label{sec:words}
\begin{figure}[h!]
\centering
\includegraphics[width=0.9\linewidth]{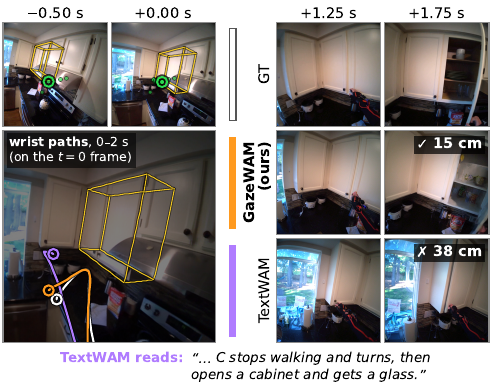}
\caption{\textbf{When gaze is clearer than words.} \narr reads a narration of the future: ``\dots\ turns, then opens a cabinet and gets a glass.'' It does not say which of the several cabinets in view is meant. \name sees only the past, follows the gaze, and opens the target cabinet; \narr opens another one.}
\label{fig:words}
\end{figure}

\begin{table}[h!]
\centering
\footnotesize
\setlength{\tabcolsep}{3pt}
\begin{tabular}{lccGcc}
\toprule
 & \multicolumn{3}{c}{R\&C@25 (\%) $\uparrow$} & End & FR \\
\cmidrule(lr){2-4}
Method & All & $\geq$1 & $\geq$3 & (cm) $\downarrow$ & (\%) $\downarrow$ \\
\midrule
\nogaze & 66.1$_{\pm 0.63}$ & 58.3$_{\pm 0.61}$ & 53.9$_{\pm 2.09}$ & 33.1$_{\pm 0.55}$ & 14.7$_{\pm 1.52}$ \\
\narr$^\dagger$ & 71.3$_{\pm 0.88}$ & 65.2$_{\pm 1.45}$ & 62.7$_{\pm 2.65}$ & 27.9$_{\pm 0.41}$ & 7.3$_{\pm 0.76}$ \\
\name & 70.5$_{\pm 0.32}$ & 64.9$_{\pm 0.71}$ & 61.9$_{\pm 1.00}$ & 30.8$_{\pm 0.36}$ & 11.1$_{\pm 1.40}$ \\
\bottomrule
\end{tabular}
\caption{\textbf{Gaze versus future narration} (mean $\pm$ s.d.\ over five samples per clip). $^\dagger$\narr reads a narration of the future; the others see only the past. End: endpoint error; FR: false reach.}
\label{tab:words}
\end{table}

Here, we compare \name with \narr, which is trained and tested with each clip’s narration of the future. Annotators write it after watching the clip; in real use, the person would have to state it in advance, which people rarely do. \narr thus shows how well the model performs when told the future. \name sees only the past, yet it picks the right object almost as often: in 70.5\% of positives, against 71.3\% for \narr (\cref{tab:words}), and with 95\% confidence it trails by at most 2.6 points (\cref{app:words}).
Because the narration also says whether and where the person moves, \narr makes fewer false reaches and better predicts where the person ends up. Gaze can also tell what the narration leaves out: in \cref{fig:words}, ``opens a cabinet'' gives the action and the object category, but not which of the visible cabinets; gaze points to the one the person opens.

\subsection{Interventions on Gaze}
\label{sec:cause}

To test whether the gain comes from gaze itself, we change only the gaze at inference and keep all else fixed (\cref{tab:cf}). The crops and the gaze tokens both follow the changed gaze.
In (a), all past gaze becomes a fixation on the target or on a distractor, another visible candidate. Fixating the distractor lowers R\&C@25 by 9.5 points and makes \name pick the distractor 2.5 times as often (\cref{tab:cfchoice}).
In (b), we use the recorded gaze of another positive from the same recording, at least 10\,s apart. Replacing gaze in both pathways lowers R\&C@25 by 7.3 points, and only in the crops or the tokens by 3.2 or 4.8.
With gaze fixed at the image center, \name scores 61.0\%, close to \nogaze on the same 617 clips (60.5\%).
The gain thus comes from where the person looks, not from extra tokens or parameters (\cref{app:cf}).

\begin{table}[h!]
\centering
\footnotesize
\setlength{\tabcolsep}{6pt}
\begin{tabular}{lcc}
\toprule
Gaze input & R\&C@25 (\%) $\uparrow$ & $\Delta$ \\
\midrule
\multicolumn{3}{l}{\textit{(a) Same clip, gaze moved to a distractor (417 positives)}} \\
Fixation on target & 68.8$_{\pm 0.80}$ & -- \\
Fixation on distractor & 59.2$_{\pm 0.82}$ & $-$9.5\sig \\
\midrule
\multicolumn{3}{l}{\textit{(b) Gaze replaced (617 positives, $\geq$1 closer)}} \\
Recorded gaze & 66.3$_{\pm 0.57}$ & -- \\
Gaze from another clip & 59.0$_{\pm 0.78}$ & $-$7.3\sig \\
\quad only in the crops & 63.1$_{\pm 0.81}$ & $-$3.2\sig \\
\quad only in the tokens & 61.5$_{\pm 0.67}$ & $-$4.8\sig \\
Gaze at the image center & 61.0$_{\pm 1.10}$ & $-$5.2\sig \\
\bottomrule
\end{tabular}
\caption{\textbf{Interventions on gaze.} Mean $\pm$ s.d.\ over five samples per clip. (a)~All context gaze is replaced by a fixation on the target or a distractor. (b)~The gaze comes from another clip, in both streams or only in the crops or tokens, or is fixed at the image center.}
\label{tab:cf}
\end{table}

\subsection{How Gaze Enters the Model}
\label{sec:ablation}

\begin{table}[t]
\centering
\footnotesize
\setlength{\tabcolsep}{3pt}
\resizebox{\columnwidth}{!}{%
\begin{tabular}{lccGccc}
\toprule
 & \multicolumn{3}{c}{$\Delta$R\&C@25 $\uparrow$} & \multicolumn{2}{c}{$\Delta$cm at $\geq$3 $\downarrow$} & $\Delta$FR \\
\cmidrule(lr){2-4} \cmidrule(lr){5-6}
Gaze input & All & $\geq$1 & $\geq$3 & Wrist & End & (\%) $\downarrow$ \\
\midrule
\textit{\nogaze (absolute)} & \textit{66.1} & \textit{58.3} & \textit{53.9} & \textit{21.6} & \textit{35.3} & \textit{14.7} \\
\midrule
Gaze as actions & +1.3\sig & +2.6\sig & +1.9 & $-$0.3 & $-$0.5 & $-$1.8\sig \\
Gaze tokens only & +3.2\sig & +5.1\sig & +5.7\sig & $-$2.2\sig & $-$2.4\sig & $-$0.6 \\
Reasoner crops & +3.2\sig & +4.6\sig & +5.4\sig & $-$2.4\sig & $-$3.0\sig & $-$2.9\sig \\
\quad + heatmap & +3.1\sig & +5.1\sig & +5.8\sig & $-$2.5\sig & $-$2.4\sig & $-$3.2\sig \\
\quad + gaze tokens (\name) & \textbf{+4.4}\sig & \textbf{+6.6}\sig & \textbf{+8.1}\sig & \textbf{$-$2.7}\sig & \textbf{$-$3.7}\sig & \textbf{$-$3.5}\sig \\
\bottomrule
\end{tabular}%
}
\caption{\textbf{How gaze enters the model} (changes w.r.t.\ \nogaze).}
\label{tab:ablation}
\end{table}

\cref{tab:ablation} compares the ways of conditioning on gaze described in \cref{sec:baselines}.
Adding gaze as numbers to the past actions helps little (+1.9 R\&C@25 with $\geq$3 closer objects). Gaze tokens alone help in choosing the object (+5.7), but barely change false reaches ($-$0.6).
Reasoner crops give a similar gain (+5.4) and also cut false reaches ($-$2.9).
Adding the crops to the gaze tokens, as in \name, raises the gain from +5.7 to +8.1 and the reduction in false reaches from 0.6 to 3.5. The two pathways are thus complementary: the crops show the reasoner \emph{what} the person looks at, and the tokens show the generator \emph{where} it is.

\section{Conclusion}
Assistants and robots that work beside people need to know what a person intends without being told. We presented \name, to our knowledge the first egocentric world action model that uses natural gaze as an intent cue to jointly forecast future video and head and wrist motion. At unseen locations, gaze raises correct reaches of the predicted hand, with the largest gains when distractors are closer to the hand. Seeing only the past, \name achieves target-reaching performance close to that of the same model given narrations of future actions. 
Gaze also reduces false reaches toward objects only looked at
and makes the generated futures more realistic. Natural gaze is thus an informative intent cue, and we hope it becomes a standard input to egocentric world action models.

\textbf{Limitations and future work.}
\name requires a wearable eye tracker, and gaze is sensitive personal data. We forecast 2\,s ahead; whether gaze also informs longer forecasts remains open. A promising direction is to use gaze as a cheap and scalable intent signal for training egocentric world action models on large unlabeled recordings, since eye-tracking glasses record it in every frame, whereas narrations of the future must be written afterwards.

{
    \small
    \bibliographystyle{ieeenat_fullname}
    \bibliography{main}
}

\clearpage
\appendix
\twocolumn[\centering\Large\textbf{Appendix}\vspace{1.0em}]
This appendix describes the evaluation protocol and implementation
and presents additional experiments and qualitative results.
We also provide a demo video on our
\href{https://gazewam.github.io/}{\textcolor{blue!65!black}{project~page}}.

\section{Evaluation Details}
\label{app:eval}

\textbf{Wristbands versus wrist joints.}
Nymeria provides two position tracks for each wrist.
One comes from the wristband that the person wears, localized in the same 3D map as the object boxes.
The other is the wrist joint of the motion-capture suit, which is the point that every model predicts.
We select clips with the wristbands, since they show most reliably whether a hand touches an object.
We score predictions with the wrist joint, for the recorded and the predicted futures alike.
At a touch, the wrist joint is farther from the object than the wristband: when the wristband is within 10\,cm of the box, the wrist joint is 12\,cm away on median.
Thresholds on the wrist joint are therefore larger.

\textbf{Test clips.}
All test clips come from the 79 test sequences, which are not used for training; the training clips are described in \cref{sec:when}.
There are two kinds: positive clips, in which the person touches a looked-at object, and look-only clips, in which the person looks at an object but does not touch it within the 2\,s future.
Model predictions are never used to select clips.
Each clip has 13 context frames (0.75\,s at 16\,fps) and 32 future frames (2\,s).
Candidates are the objects of interactable categories whose 3D boxes lie 0.15--1.5\,m from a recorded wrist joint at the last context frame: tables, storage, appliances, sinks, screens, lamps, seats, and small objects such as jars and hangers.
Nearer objects are already at the hand, and 1.5\,m covers the targets of 99.8\% of positives.
The target object is always included, giving 11.3 candidates per clip on average.

\textbf{Positive clips.}
We start from every touch of an object in the test sequences and keep only those that pass all five rules below.
These rules make the target and the time of contact unambiguous, so that reaches are scored fairly.
(i)~The target has a 3D box, so contact and the distances to all candidates are measured in 3D.
(ii)~The gaze ray hits the box for at least a third of the context, so the person is clearly looking at it, not just glancing.
(iii)~Both wristbands stay at least 20\,cm from the box during the context, twice the contact distance of (iv), and at least 15\,cm in the 2\,s before it, so the hand is not already at the object.
(iv)~A hand then touches the box (wristband within 10\,cm) 0.5--2\,s after the context. This must be the first touch of a new object, not a re-grasp. The 2\,s limit is the prediction horizon. The 0.5\,s limit removes touches already under way. It also matches studies of eye--hand coordination, in which the eyes land on an object about 0.5--1\,s before the hand reaches it~\cite{land1999roles,johansson2001eyehand}.
(v)~We drop touches of chairs, couches, beds, and toilets made while walking if the object is also the nearest or the faced candidate, since sitting down there follows from walking alone.

\textbf{Look-only clips.}
In these clips, the person looks at a reachable object, both wristbands stay more than 30\,cm from it during the context and the 2\,s future, and no touch follows.

\textbf{Difficulty groups.}
The groups in \cref{tab:main} ($\geq$1, $\geq$3) are defined by how many candidates are closer to the hand than the target at the last context frame.
The groups include every positive that meets their condition and never depend on model predictions.

\textbf{Distances.}
The model predicts the head motion and the wrist poses relative to the head, not positions in the world.
To compare the wrists with the 3D boxes, we convert them to the world frame.
Starting from the true head pose at the last context frame, we accumulate the predicted head motion frame by frame and attach the predicted wrists to each head pose.
The same conversion applied to the ground-truth actions recovers the true wrists to within $10^{-6}$\,m, so it adds no error of its own.
The distance from a wrist to a candidate is measured to the nearest point of the candidate's oriented 3D box, and is zero when the wrist is inside the box.
We use the closer of the two wrists and take the minimum over 0.5--2\,s, that is, how close the hand gets to the object.
When two candidates are equally close, for example when a wrist lies inside two overlapping boxes, the choice is split evenly between them.

\textbf{Statistics.}
A test sequence is one continuous Nymeria recording of one person, and a clip is a 2.75\,s window cut from it, so each sequence yields many clips.
Metrics are averaged over the samples of a clip, then over all clips.
For the 95\% confidence intervals, we resample, with replacement, the test sequences that contain clips of the evaluated set and recompute the metric on all their clips.
We repeat this 2,000 times and report the middle 95\% of the results.
Resampling whole sequences rather than single clips keeps the clips of one recording together, so the intervals reflect how results vary across people and scenes, not only across clips.

\textbf{Threshold.} We set the reach threshold $\tau$ from the recorded future alone, before scoring any model (\cref{tab:thresh}).
We track the wrist joint, which sits behind the fingers: at a touch, it is 12\,cm from the box on median and within 23\,cm in 90\% of cases, so a small $\tau$ misses real touches. This is why $\tau$ is larger than the distances in the clip rules of \cref{app:eval}.
Those rules measure the wristband.
$\tau$ instead applies to the wrist joint, which stays farther from the box even during a touch. With $\tau{=}25$\,cm, the reach criterion applied to the recorded wrists detects the touch in 98.4\% of positive clips and wrongly reports a reach to the looked-at object in only 2.1\% of look-only clips, so we use 25\,cm throughout. In 144 of the 1,245 positives, the recorded wrist joint already starts within 25\,cm of the target; both models solve these easily (R\&C 89.4\% vs.\ 90.6\%).
Without them, the gain of \name rises from +4.4 to +4.8 points (95\% CI [+3.2, +6.4]), and every clip at $\geq$3 starts beyond 25\,cm. The gain of \name over \nogaze is significant at every threshold from 15 to 30\,cm. \cref{tab:thresh} shows this for both models: the gain in R\&C holds over all positives and at $\geq$3, the false reach of \name is lower at every threshold, and \name ranks first among all methods that predict a trajectory (GazeMotion, UniEgoMotion, and $\pi_{0.5}$, each with and without gaze, and \nogaze) at every threshold. The gain holds for every target size, from small objects to furniture (\cref{tab:size}).

\textbf{R\&C@25 of the recorded future.}
Scored as a prediction, the recorded future reaches R\&C@25 of 90.0\% on positives (86.5\% at $\geq$1, 81.5\% at $\geq$3), although the person touches the target in every one.
The loss comes from the choose condition: in 124 of the 144 positives where it does not fully pass, the recorded wrist does come within 25\,cm of the target, but another candidate box is as close or closer.
These are adjacent or nested boxes, such as a sink and the cabinet below it, and since the wrist joint lies about 12\,cm behind the fingertips, it can end closer to the neighbor than to the touched target.
Both models are scored on the same clips and candidates.

\textbf{Gain on unambiguous targets.}
\cref{tab:clean} restricts the positives to those with an unambiguous target: (i)~the recorded future scores 1 (1,101 positives), or (ii)~the recorded wrist comes at least 10 or 20\,cm closer to the target than to any other candidate (892 and 612).
The R\&C@25 of the recorded future then rises to 99--100\% in every group, while the gain of \name is unchanged: +4.2, +6.7, and +8.6 points for (i), and +3.7, +5.6, and +8.2 or +3.9, +7.4, and +11.1 for (ii) (all, $\geq$1, $\geq$3; all 95\% CIs exclude zero).

\begin{table}[h]
\centering
\footnotesize
\setlength{\tabcolsep}{2pt}
\begin{tabular}{lcccccccc}
\toprule
 & \multicolumn{2}{c}{Recorded reach (\%)} & \multicolumn{4}{c}{R\&C (\%)} & \multicolumn{2}{c}{False reach (\%)} \\
\cmidrule(lr){2-3} \cmidrule(lr){4-7} \cmidrule(lr){8-9}
$\tau$ & Positives & Look-only & Base & Gaze & $\Delta$ & $\Delta_{\geq 3}$ & Base & Gaze \\
\midrule
15\,cm & 82.6 & 0.0 & 51.7 & 54.8 & +3.1\sig & +5.1\sig & 5.3 & 4.2 \\
20\,cm & 93.7 & 0.2 & 60.0 & 63.9 & +3.9\sig & +6.7\sig & 9.1 & 6.8\sig \\
25\,cm & 98.4 & 2.1 & 66.1 & 70.5 & +4.4\sig & +8.1\sig & 14.7 & 11.1\sig \\
30\,cm & 99.4 & 8.1 & 70.1 & 74.5 & +4.4\sig & +6.7\sig & 20.5 & 17.9\sig \\
\bottomrule
\end{tabular}
\caption{\textbf{Reach threshold, tested on the recorded future.} Recorded reach: percentage of the 1,245 positives in which the recorded wrist joint comes within $\tau$ of the target, and of the 516 look-only clips in which it comes within $\tau$ of the looked-at object. It uses the reach criterion alone, while R\&C also requires the choose condition. We use $\tau{=}25$\,cm. $^*$95\% CI excludes zero (for false reach, of the difference).}
\label{tab:thresh}
\end{table}

\begin{table}[h]
\centering
\footnotesize
\setlength{\tabcolsep}{2.2pt}
\begin{tabular}{lrccrcrc}
\toprule
 & \multicolumn{3}{c}{All} & \multicolumn{2}{c}{$\geq$1} & \multicolumn{2}{c}{$\geq$3} \\
\cmidrule(lr){2-4} \cmidrule(lr){5-6} \cmidrule(lr){7-8}
Target size & $n$ & Gain & 95\% CI & $n$ & Gain & $n$ & Gain \\
\midrule
\multicolumn{8}{l}{\emph{Size groups}} \\
Small ($<$60\,cm) & 71 & +11.8\sig & [+4.9, +17.9] & 58 & +13.4\sig & 27 & +13.3\sig \\
60--100\,cm & 384 & +4.3\sig & [+1.6, +7.1] & 240 & +5.7\sig & 98 & +5.6\sig \\
100--200\,cm & 495 & +3.9\sig & [+1.6, +6.2] & 279 & +6.3\sig & 90 & +8.6\sig \\
Large ($\geq$200\,cm) & 295 & +3.8\sig & [+1.3, +6.4] & 159 & +5.8\sig & 58 & +9.0\sig \\
\midrule
\multicolumn{8}{l}{\emph{Small targets, other cutoffs}} \\
$<$40\,cm & 39 & +10.0\sig & [+1.5, +19.7] & 33 & +12.4\sig & 13 & +15.4 \\
$<$50\,cm & 50 & +11.6\sig & [+2.7, +18.3] & 43 & +14.0\sig & 19 & +12.6 \\
$<$75\,cm & 113 & +10.5\sig & [+4.8, +15.3] & 84 & +12.0\sig & 36 & +10.3\sig \\
\bottomrule
\end{tabular}
\caption{\textbf{Gain by target size.} Gain of \name over \nogaze in R\&C@25 (points), with the 1,245 positives grouped by the longest edge of the target's 3D box; $n$: positives in each cell. Of the 71 targets under 60\,cm, 42 are \emph{Anything} objects in NymeriaPlus~\cite{detone2026nymeriaplus}, often moved items such as cups, bags, and bottles. At a stricter 15\,cm threshold, their gain is +11.3\sig. $^*$95\% CI excludes zero.}
\label{tab:size}
\end{table}

\begin{table}[h]
\centering
\footnotesize
\setlength{\tabcolsep}{2.4pt}
\begin{tabular}{lcccccc}
\toprule
 & \multicolumn{3}{c}{Recorded future (\%)} & \multicolumn{3}{c}{Gain of \name} \\
\cmidrule(lr){2-4} \cmidrule(lr){5-7}
Positives & All & $\geq$1 & $\geq$3 & All & $\geq$1 & $\geq$3 \\
\midrule
All (\cref{tab:main}) & 90.0 & 86.5 & 81.5 & +4.4\sig & +6.6\sig & +8.1\sig \\
(i) Recorded future passes & 100 & 100 & 100 & +4.2\sig & +6.7\sig & +8.6\sig \\
(ii) Margin $\geq$10\,cm & 98.9 & 99.6 & 99.4 & +3.7\sig & +5.6\sig & +8.2\sig \\
(ii) Margin $\geq$20\,cm & 99.2 & 100 & 100 & +3.9\sig & +7.4\sig & +11.1\sig \\
\bottomrule
\end{tabular}
\caption{\textbf{R\&C@25 on unambiguous targets.} Recorded future: R\&C@25 of the recorded future. Gain: \name over \nogaze (points). Margin: the recorded wrist comes this much closer to the target than to any other candidate. $^*$95\% CI excludes zero.}
\label{tab:clean}
\end{table}

\section{Metrics}
\label{app:metrics}
This section defines every metric in the paper.
We group them as in \cref{tab:main}: the decision, the accuracy of the predicted motion, and the realism of the generated motion and video, followed by standard per-frame metrics.
Clips, candidates, wrist distances, and confidence intervals follow \cref{app:eval}.
Unless noted otherwise, a metric is averaged over the samples of a clip and then over clips.
A relative change is the difference between \name and \nogaze, divided by the \nogaze value.

\subsection{Decision}
\label{app:decision}
Both decision metrics use the wrist distances of \cref{app:eval}: for each candidate, the distance from the closer wrist to its 3D box, minimized over 0.5--2\,s.
\emph{R\&C@25} counts a positive as correct when two conditions hold.
First, a predicted wrist comes within 25\,cm of the target's 3D box between 0.5 and 2\,s (reach).
Second, the target is the candidate that the predicted wrists come closest to (choose). When several candidates are equally close, the credit is split evenly among them.
\emph{False reach} is the percentage of the 516 look-only clips in which a predicted wrist comes within 25\,cm of the looked-at object's 3D box between 0.5 and 2\,s. We do not add the choose condition, so any approach to the looked-at object counts as a false reach, even if another candidate ends up closer.
This makes the test stricter for the models.
\cref{tab:thresh} explains the 25\,cm threshold.
\cref{tab:more} also checks, for each clip, whether all five, at least three, or at least one of the samples pass R\&C@25.

\textbf{What the models do on look-only clips.}
\label{app:lookonly}
A rule that reaches for the candidate looked at longest in the past 0.75\,s, with ties split, picks the target in 97.2\% of positives, because positives are selected by gaze, but it also reaches for the looked-at object in 94.2\% of look-only clips. A model could also lower its false reach by simply moving less.
To rule this out, we split the 516 look-only clips by what the person actually does: in 357 they touch nothing, and in 159 they touch another object instead (their recorded wrist comes within 25\,cm of another candidate).
In both groups, \name reaches for the looked-at object less often than \nogaze (3.5 points less in each, significant).
When the person touches nothing, \name also more often predicts that they touch nothing (79.8\% vs.\ 77.4\% of samples; +2.5, 95\% CI [+0.4, +5.0]).
When the person touches another object, \name reaches that object slightly more often than \nogaze (67.3\% vs.\ 64.8\%).
So \name does not simply move less: it avoids the object the person only looks at, yet still reaches the one they actually touch.

\subsection{Motion Accuracy}
\label{app:accuracy}
\emph{Wrist--target} is the closest that a predicted wrist comes to the target's 3D box between 0.5 and 2\,s, in cm.
R\&C@25 only checks whether this distance is below 25\,cm; wrist--target keeps the actual value, so a near miss still scores better than a reach elsewhere.
\emph{Endpoint error} measures where the person ends up.
It is the distance on the ground plane between the predicted and recorded head positions at the end of the 2\,s future, using the head segment of the motion-capture suit for every method.

\subsection{Generative Metrics}
\label{app:gen}
These metrics ask whether the generated futures look like real ones.
\cref{tab:main} reports four of them: the energy score and motion FID for head and wrist motion, and FVD and frame FID for video.
\cref{tab:gen} reports all of them, together with the per-frame metrics of \cref{app:std}, for three groups of clips: positives (look-then-touch), look-only clips, and ordinary clips that are neither.

\textbf{Motion representation.}
For these metrics, a motion is the 3D positions of the head and both wrists, at each of the 32 future frames, so it has $32 \times 3 = 96$ positions.
All positions are expressed relative to the head pose at the last context frame.
Generated and recorded motions use the same representation. In both, the head point is the head segment of the motion-capture suit.

\textbf{Energy score.}
For a clip with samples $x_1, \dots, x_n$ and recorded future $y$, the energy score~\cite{gneiting2007strictly} is
\begin{equation}
\mathrm{ES} = \frac{1}{n}\sum_{i}\lVert x_i - y\rVert - \frac{1}{2n(n-1)}\sum_{i \neq j}\lVert x_i - x_j\rVert,
\end{equation}
where $\lVert\cdot\rVert$ is the Euclidean norm over all 96 positions.
The first term rewards samples close to the recorded future, and the second rewards samples that differ from each other.
This makes the energy score a proper scoring rule: it is lowest when the samples follow the real distribution of futures, not when they collapse to one average future.
The norm adds up the errors of all 96 positions, so we divide the score by $\sqrt{96}$ to express it per position.
A deterministic prediction, for which the second term is zero, then scores exactly its root-mean-square position error in cm.

\textbf{Motion FID.}
Motion FID compares the whole set of generated futures with the set of recorded futures, as FID does for images.
No standard feature encoder exists for head and wrist motion, so we train one, following~\cite{xiu2025egotwin}.
It is a 1D-convolutional autoencoder with a 32-d bottleneck.
It is trained only to reconstruct the recorded futures of 19,123 random training clips, reaches an error of 2.4\,cm on 2,079 held-out ones, and is then frozen.
An encoder trained with another seed gives the same conclusions.
We fit Gaussians $\mathcal{N}(\mu_g, \Sigma_g)$ and $\mathcal{N}(\mu_r, \Sigma_r)$ to the features of the generated and recorded sets and compute their Fr\'echet distance
\begin{equation}
\mathrm{FD} = \lVert \mu_g - \mu_r \rVert^2 + \mathrm{Tr}\big(\Sigma_g + \Sigma_r - 2(\Sigma_g \Sigma_r)^{1/2}\big).
\end{equation}
Each generated set holds one sample per clip, so we compute one distance for each of the five sample indices and average them.
\cref{tab:main} reports the result $\times$100.
GazeMotion and UniEgoMotion predict body joints in world coordinates, so we first express their head and wrists relative to the head pose at the last context frame.
They save more predictions per clip than our models (8 for GazeMotion, 16 for UniEgoMotion), and we average the distance over them.

\textbf{Video.}
FVD~\cite{unterthiner2019fvd} and frame FID~\cite{heusel2017gans} apply the same Fr\'echet distance to video features.
For FVD, each 32-frame future becomes one 400-d feature from an I3D network trained on Kinetics-400.
For frame FID, every frame becomes one 2048-d Inception feature, and the frames of all clips form one set.
All videos are compared at 256$\times$256.
The recorded futures are also encoded and decoded by the video autoencoder, so the generated and recorded videos share its reconstructions.
As for motion FID, each sample index forms one generated set, and we average over the five sets.
The external methods do not generate video, so they have no video scores.

\textbf{Statistics.}
All intervals use the paired bootstrap over test sequences of \cref{app:eval}.
The energy score is computed per clip, so it uses the 2,000 resamples there.
The distribution metrics must be refitted in every resample, so motion FID and FVD use 1,000 resamples, and frame FID uses 200, since it refits a 2048-d covariance each time.
Every significant interval excludes zero by a wide margin.

\textbf{Results.}
\cref{tab:gen} gives all positives, the look-only clips, and the ordinary clips.
Ordinary clips are 2,048 randomly sampled test clips that are neither positives nor look-only clips. They are drawn from all 79 test sequences in proportion to sequence length and overlap neither each other nor any positive. On positives, \name generates motion and video that are significantly closer to real ones.
On look-only clips, no difference is significant.
On ordinary clips, FVD and frame FID drop by 6\% and 7\%, both significantly, while motion FID and the energy score change by $-$5.2\% and $-$0.6\% (not significant).

\begin{table}[t]
\centering
\footnotesize
\setlength{\tabcolsep}{6pt}
\begin{tabular}{lccc}
\toprule
 & Positives & Look-only & Ordinary \\
\midrule
\multicolumn{4}{l}{\textit{Generative: generated futures vs.\ recorded ones}} \\
Motion FID & $-$15.2\sig & +2.0 & $-$5.2 \\
Energy score & $-$5.3\sig & $-$1.6 & $-$0.6 \\
Video FVD & $-$6.7\sig & $-$3.2 & $-$5.9\sig \\
Video frame FID & $-$9.6\sig & $-$2.5 & $-$6.5\sig \\
\midrule
\multicolumn{4}{l}{\textit{Per-frame: each sample vs.\ the one recorded future}} \\
LPIPS & $-$1.3\sig & $-$0.4 & $-$0.3 \\
PSNR & +0.5\sig & +0.2 & +0.1 \\
Wrist error & $-$2.0\sig & $-$1.7\sig & $-$0.4 \\
Head error & $-$5.4\sig & $-$1.8 & $-$1.0 \\
\bottomrule
\end{tabular}
\caption{\textbf{Generative and per-frame metrics}: change of \name relative to \nogaze (\%; lower is better, except PSNR), five samples per clip. Positives: all 1,245; look-only: the 516 clips of \cref{tab:main}; ordinary: 2,048 random test clips that are neither positives nor look-only clips. Per-frame metrics are shown for completeness (\cref{app:std}). $^*$95\% CI excludes zero.}
\label{tab:gen}
\end{table}

\subsection{Standard Metrics}
\label{app:std}
Standard metrics compare each sample, frame by frame, with the one recorded future, which suits intent poorly.
First, the same intent can play out in many ways (\cref{sec:eval}), and every valid alternative such as another path to the same cabinet counts as error.
Second, a correct reach that starts slightly late is penalized in every frame.
Third, these errors are lowest for a blurry average of the plausible futures, not for any realistic one~\cite{mathieu2016deep}.
Also, visual quality alone does not predict task success~\cite{zhang2025worldinworld}.
Therefore, we report these metrics only for completeness.

LPIPS (AlexNet backbone) compares the 256$\times$256 generated frames with the recorded future and is averaged over the 32 future frames. PSNR compares the decoded 480$\times$480 frames, using one mean squared error over all 32 frames. The wrist error is the position error of the wrists relative to the head, and the head error is the error of the head position, both averaged over the 2\,s. SSIM and the wrist rotation error behave like PSNR and the wrist position error and are omitted.
The future gaze error in \cref{tab:more} is the mean angle between the predicted and recorded gaze directions over the future frames with valid gaze.

The bottom of \cref{tab:gen} gives the change of \name relative to \nogaze.
On the positives, \name improves every per-frame metric significantly.
These gains are consistent with the R\&C@25 gains, but per-frame metrics do not directly assess object selection: most frames do not depend on which object is chosen. Per-frame metrics are a weak test of intent.

\section{Reach Success Across Five Samples}
\label{app:more}

\begin{table}[h!]
\centering
\small
\setlength{\tabcolsep}{5pt}
\begin{tabular}{lccG}
\toprule
 & All positives & $\geq$1 closer & $\geq$3 closer \\
\midrule
\multicolumn{4}{l}{\textit{R\&C@25, all 5 samples pass (\%) $\uparrow$}} \\
\nogaze & 42.3 & 33.8 & 29.8 \\
\name & 46.2\sig & 39.0\sig & 36.8\sig \\
\multicolumn{4}{l}{\textit{R\&C@25, $\geq$3 of 5 samples pass (\%) $\uparrow$}} \\
\nogaze & 68.4 & 59.8 & 56.3 \\
\name & 72.9\sig & 66.9\sig & 63.2\sig \\
\multicolumn{4}{l}{\textit{R\&C@25, $\geq$1 of 5 samples pass (\%) $\uparrow$}} \\
\nogaze & 85.5 & 80.6 & 76.3 \\
\name & 89.9\sig & 86.4\sig & 82.5\sig \\
\multicolumn{4}{l}{\textit{Future gaze error ($^\circ$) $\downarrow$}} \\
\nogaze & 14.7 & 14.9 & 14.8 \\
\name & 13.3\sig & 13.4\sig & 13.0\sig \\
\bottomrule
\end{tabular}
\caption{\textbf{Reach success across five samples, and future gaze error.} Each R\&C@25 row gives the percentage of clips in which all five, at least three, or at least one of the five samples pass R\&C@25. $\geq$1 / $\geq$3 closer: positives with at least one or three other candidates closer to the hand than the target. Future gaze error: \cref{app:std}. $^*$95\% CI excludes zero.}
\label{tab:more}
\end{table}

Each clip has five samples, drawn with five inference seeds shared by both models.
\cref{tab:more} reports how often all five, at least three, or at least one of them give a correct reach.
\name improves all three over \nogaze, and every gain is significant.
At $\geq$3, all five samples are correct 7.0 points more often, at least three 6.8 points more often, and at least one 6.1 points more often.
Therefore, the gain does not come from a single lucky sample.
\name moves most of its samples to the intended object.

\textbf{Reaches picked without gaze.}
\label{app:natreach}
In every positive clip, the person looks at the target for at least a third of the context, so one may ask whether the gain comes from this selection. Therefore, we also test on reaches picked without gaze. From all 4,420 test windows in the test videos where the person's hand comes within 20\,cm of an object in the next 0.5--2\,s, we draw 1,200 at random. We split them by what the person had looked at, where a look means that the gaze stayed on an object for at least a third of the past 0.75\,s.
In 264, the person had looked at the target first, as in our positives, and gaze raises R\&C@25 by 4.3 points ([+1.8, +7.2]), about the same as on positives.
In 98, the person had looked at a different object before touching the target, and gaze neither helps nor hurts ($-$0.07 [$-$5.6, +5.0]).
In the remaining 838, the person had looked at neither the target nor any other nearby object, and gaze still helps a little (+2.1 [+0.7, +3.2]).

Note that the 20 cm rule, without gaze filtering, can select cases where the hand simply passes near an object without touching it. People usually look at objects before using them \cite{land1999roles,land2001what,johansson2001eyehand,belardinelli2024gaze}, and in kitchens they look at nearly every object before picking it up~\cite{perrett2025hdepic}. Our main positives require a look followed by a new hand approach to the same object, helping select meaningful object interactions.

\section{Implementation Details}
\label{app:impl}
\textbf{Data.} The public Nymeria release has 1,100 sequences. We keep those recorded by a single person, with all our inputs (head video, SLAM poses, personalized gaze, and body and wrist motion) and with the 3D object boxes our metrics use. We drop six scripted scenarios without object use: body stretch, workout, dance, charades, do-as-I-command, and Simon says. Each kept sequence also contains at least one narrated object interaction. This leaves 462 sequences from 39 locations. We split them by location, and each participant records at only one location. Training uses 383 sequences from 31 locations (131 participants), and testing uses 79 sequences from the other 8 locations (27 participants), so no location or participant appears in both. Two of the test locations were recorded at about 15\,fps. For them, we take the nearest frame at each 16\,fps step. Their gaze was recorded at 30\,Hz, so we keep every third sample to match the 10\,Hz gaze of the other recordings.

\textbf{Training.} We follow the official action post-training setup of Cosmos3-Nano~\cite{nvidia2026cosmos3}.
We use AdamW with $\beta=(0.9, 0.99)$, $\epsilon=10^{-8}$, and weight decay 0.05, as in the official setup.
It decays the learning rate linearly to zero without warm-up, from a peak of $8\times10^{-5}$ for a batch of 8,192 clips.
Our batch is 8$\times$ smaller, so we scale the peak by $\sqrt{1/8}$ to $2.83\times10^{-5}$ and decay it over our 10k steps.
The gaze-token modules use five times this rate, as the official setup does for its newly added action modules.
It also weights the video and action losses by 10 each, raising the video weight from the Cosmos3-Nano default of 1, so that both outputs receive gradients of similar size.
Our windows keep the official noisy future (8 latent frames and 32 action rows) but have a longer clean context.
Each loss is averaged over the whole window, so the longer context would shrink the weight of the noisy future.
Therefore, we scale the video weight by 12/9 and the action weight by 44/33, the ratios of our window lengths to the official ones (both weights become 13.3).
We keep an EMA of the parameters, as the official setup does, and evaluate with the EMA weights. For sampling, we use classifier-free guidance on the fixed caption, and training removes the caption for 10\% of the clips. Each batch of 1,024 clips from the 383 training sequences mixes random clips, look-then-touch clips whose target is neither the nearest nor the faced object, other look-then-touch clips, and look-only clips in a 7:2:2:5 ratio.
Training takes about 5.6 days on 16 H100 GPUs.
\nogaze uses the same data and settings, and differs only in having no gaze input.
The ablation variants in \cref{tab:ablation} also share these settings and differ only in how gaze enters the model.
All models are evaluated at the final 10k-step checkpoint, fixed before evaluation.

\subsection{Baselines}
\label{app:baselines_train}
\textbf{Fair comparison.}
All trainable baselines use the same training data as \name: the 383 training sequences, the same mix of clips in each batch (7:2:2:5), and the same 0.75\,s of context and 2\,s of future at 16\,fps. Unless noted, we use each method's official code and hyperparameters.
Each method is run with and without gaze under otherwise identical settings, and all methods are scored with the same evaluation.

\textbf{GazeMotion}~\cite{hu2024gazemotion} forecasts full-body motion from past body poses and eye gaze.
It needs the whole skeleton, so we give it the past positions of all 23 joints from Nymeria's motion capture, which is more body information than \name receives.
We score only its predicted head and wrists.
We train it from scratch with the authors' settings for Aria glasses data (Adam, learning rate 0.01, batch 32, 100 epochs).
The version without gaze is identical except that it receives no gaze.
GazeMotion predicts a single deterministic future, so we train 8 models with different seeds and average their results.

\textbf{UniEgoMotion}~\cite{patel2025uniegomotion} is a diffusion model that forecasts a person's body motion from egocentric video and past motion.
We give it the same past frames and past head and wrist poses as \name. As in the original model, the frames enter as DINOv2 image features.
The original model has no gaze input. For its gaze version, we add one token per context frame, built from the gaze point and the DINOv2 feature of the gaze crop that \name uses.
We train it with the authors' forecasting setup and optimizer (AdamW, learning rate $3\times10^{-5}$, batch 64, 350 epochs), and score its predicted head and wrists.
We train 8 models with different seeds and draw 2 samples from each.

$\mathbf{\pi_{0.5}}$~\cite{intelligence2025pi05} is a vision-language-action model. Here, its actions are the future head and wrist poses.
Its three image inputs are designed for three cameras. We feed them the first, middle, and last context frames instead, with the same fixed text prompt as \name.
Its state holds the current head and wrist pose. For its gaze version, we also add the gaze points of all 13 context frames, the same ones \name uses.
We fine-tune all weights from the released base model with the authors' recipe (AdamW, learning rate $2.5\times10^{-5}$ with cosine decay, batch 32) for 320k steps, so it sees as many training clips as \name.
We draw five samples per clip with the same random seeds as \name.

\textbf{STAformer}~\cite{murlabadia2024staformer} detects the next object a person will touch, from the last context frame and 16 frames sampled over the past 0.75\,s.
We label every training window from the recorded wrists.
If a wrist comes within 20\,cm of a visible candidate 0.5--2\,s later, that object's box is the label; otherwise, the window is a negative with no box.
We train it with the authors' recipe on 359 of the training sequences. As the authors do, we keep the epoch that scores best on the other 24, which serve as a validation set.
The gaze version adds a gaze heatmap to its image features, initialized so that it starts identical to the version without gaze.
It predicts no trajectory. Instead, it outputs the candidate that matches its highest-scoring box. If that box scores below a threshold tuned on the 24 validation sequences, it outputs none.

\textbf{VLM reasoner.}
We query the frozen reasoner of Cosmos~3, the same Qwen3-VL model that \name uses, without any training.
It sees seven frames from the past 0.75\,s; on the last one, the visible candidates are outlined and labeled with letters.
We ask which labeled object the person will touch in the next 2\,s, or none, and take the most likely answer.
The gaze version also marks the gaze point on each frame and mentions it in the question.

\textbf{\narr} uses the same model and training recipe as \nogaze. The only difference is its text prompt.
Instead of the fixed caption, it reads the clip's Nymeria narration, which describes the future actions, both during training and at test time.

\textbf{Why a world action model?}
We want the model to read intent from gaze.
Head and wrist poses alone say less about intent: a hand moving forward may open the cabinet or just reach past it.
The future video makes the intended interaction explicit, for example the cabinet door being opened.
In a world action model, video and action tokens attend to each other in every layer, so the action prediction can draw on this picture of the interaction.
Methods that predict only poses gain less from gaze: GazeMotion and $\pi_{0.5}$ improve by about one point at $\geq$3, while our model improves by 8.1.
The same model also provides a video forecast at test time: a robot or an assistant sees not only where the hands go, but also what the person is about to do, such as which door they open.

\subsection{A Second World Action Model}
\label{app:motus}
The gains in anticipating the intended interaction are not specific to Cosmos~3.
We implement Motus~\cite{bi2025motus} as a second backbone, with the same inputs as our Cosmos~3-based models.
Like Cosmos~3, Motus follows a reasoner--generator design.
Its frozen Qwen3-VL-2B reasoner provides visual and language features to a small understanding expert.
The video generator, Wan2.2-TI2V-5B, is a diffusion transformer that denoises video latents encoded by a VAE.
A separate action expert denoises action tokens alongside it.
The understanding, video, and action experts share attention at every layer, so video and action generation can use the reasoner's features.

We fine-tune Motus from its released weights on our video latents and head and wrist actions.
Its action input and output layers are new, since it was pretrained on robot actions.
Without gaze, its reasoner reads the fixed caption, as in \nogaze. With gaze, it also reads the 13 gaze crops and the intent question, and its generator receives the gaze tokens, as in \name.
Both versions use our data, batch, optimizer, learning rate (5$\times$ for new layers), and EMA.
We keep the Motus noise schedule and train for 10k steps.
We draw five samples per clip with the same seeds and score them as in \cref{tab:main}.

Gaze improves both intent decisions on Motus as well: \emph{which} object to reach and \emph{whether} to reach at all.
Correct reaches rise by 3.3 points over all positives.
The gain is 4.6 when another object is closer to the hand, and 5.2 with three or more closer objects.
False reaches fall by 2.0 points. Gaze also improves wrist--target distance, endpoint error, motion FID, the energy score, and FVD.
The gains are slightly smaller than on Cosmos~3, but both backbones support the same finding.

{
\begin{center}
\footnotesize
\setlength{\tabcolsep}{4pt}
\begin{tabular}{lcccc}
\toprule
 & Motus & + gaze & $\Delta$ & $\Delta$ Cosmos~3 \\
\midrule
R\&C@25, all (\%) $\uparrow$ & 58.5 & 61.8 & +3.3\sig & +4.4\sig \\
R\&C@25, $\geq$1 (\%) $\uparrow$ & 51.2 & 55.8 & +4.6\sig & +6.6\sig \\
R\&C@25, $\geq$3 (\%) $\uparrow$ & 47.1 & 52.3 & +5.2\sig & +8.1\sig \\
False reach (\%) $\downarrow$ & 12.9 & 10.9 & -2.0\sig & $-$3.5\sig \\
Wrist--target, all (cm) $\downarrow$ & 19.5 & 18.4 & $-$1.1\sig & $-$1.2\sig \\
Wrist--target, $\geq$1 (cm) $\downarrow$ & 21.2 & 19.9 & $-$1.4\sig & $-$1.7\sig \\
Endpoint error, all (cm) $\downarrow$ & 37.2 & 35.4 & $-$1.7\sig & $-$2.3\sig \\
Endpoint error, $\geq$1 (cm) $\downarrow$ & 39.6 & 37.4 & $-$2.2\sig & $-$3.5\sig \\
Motion FID ($\times$100) $\downarrow$ & 38.5 & 35.4 & $-$3.1\sig & $-$4.1\sig \\
Energy score (cm) $\downarrow$ & 21.0 & 20.3 & $-$0.7\sig & $-$0.9\sig \\
FVD $\downarrow$ & 137.6 & 131.3 & $-$6.3\sig & $-$5.3\sig \\
Frame FID $\downarrow$ & 21.0 & 20.6 & $-$0.4 & $-$0.9\sig \\
\bottomrule
\end{tabular}

\vspace{3pt}
Motus with and without gaze. Differences are computed before rounding. $\Delta$ Cosmos~3: gain of \name over \nogaze (\cref{tab:main}). $^*$: 95\% CI excludes zero.
\end{center}
}

\section{Gaze versus Future Narration}
\label{app:words}
This section adds the statistics behind \cref{sec:words}.
Paired with \narr on the same clips and sampling seeds, \name differs in R\&C@25 by $-$0.7 points over all positives (95\% CI [$-$2.9, +1.3]; one-sided 95\% bound $-$2.6), by $-$0.2 at $\geq$1 ([$-$3.4, +2.8]), and by $-$0.8 at $\geq$3 ([$-$5.8, +4.1]); every interval includes zero.
When another candidate of the target's category is present (817 positives), so that words cannot single out the target, \name is slightly ahead (71.1\% vs.\ 70.6\%). Over all positives, \name recovers 86\% of the R\&C@25 gain of \narr over \nogaze.
\narr reaches the looked-at object less often on look-only clips (7.3\% vs.\ 11.1\%) and has a 3.0\,cm lower endpoint error (\cref{tab:words}), since the narration often says where the person moves next.

\cref{app:qual_words} shows qualitative examples.

\section{Interventions on Gaze}
\label{app:cf}
\textbf{Moving the fixation to a distractor.}
In \cref{tab:cf}a, we replace all context gaze by a fixation on the target or on a distractor, keeping everything else fixed.
\cref{tab:cfchoice} shows which object \name then acts on.
With the fixation on the distractor, \name picks the distractor 2.5 times as often (5.8\% vs.\ 2.3\% of samples), while each other candidate rises only from 2.1\% to 2.8\%.
So the model follows the new fixation instead of choosing at random.
The shift is larger when the distractor has the same category as the target (from 2.0\% to 7.5\%).
Also, the intervention does not break the generated video.
The video does not freeze: its average pixel change between consecutive frames is 99\% of that in the recorded video (97\% with the fixation on the target).
Its PSNR to the recorded future drops by only 0.15\,dB.

\textbf{Video and predicted reach change together.}
This intervention also tests whether the generated video changes when the predicted reach changes. The samples with the fixation on the target and on the distractor use the same sampling noise, so we compare them in pairs with the recorded future, in which the person touches the target.
If the predicted wrists stay on the target when the fixation moves to the distractor, the SSIM to the recorded future drops by only 1.7\%.
If the predicted wrists leave the target, it drops by 9.0\%; if they move to the distractor, by 15.4\%.
Both drops are significantly larger than 1.7\%, also after controlling for the change in head-pose error, which moves the camera.
Hence, the video changes when the wrists change.

\begin{table}[h]
\centering
\footnotesize
\begin{tabular}{lccc}
\toprule
 & \multicolumn{2}{c}{Fixation on} & \\
\cmidrule(lr){2-3}
\% of samples & target & distractor & $\Delta$ \\
\midrule
\multicolumn{4}{l}{\textit{Positives (416 clips)}} \\
Picks the target & 76.8 & 68.2 & $-$8.6\sig \\
Picks the distractor & 2.3 & 5.8 & +3.5\sig \\
Picks each other candidate (mean) & 2.1 & 2.8 & +0.7\sig \\
\midrule
\multicolumn{4}{l}{\textit{Same-category distractor (189 clips)}} \\
Picks the distractor & 2.0 & 7.5 & +5.5\sig \\
\bottomrule
\end{tabular}
\caption{\textbf{Which object \name picks} when the fixation moves from the target to a distractor (five samples per clip). Picks: the candidate that the predicted wrists come closest to (no 25\,cm reach test). Positives: the 416 of 417 clips that have a candidate besides the target and the distractor. $^*$95\% CI excludes zero.}
\label{tab:cfchoice}
\end{table}

\textbf{Gaze from another clip.}
In \cref{tab:cf}b, we replace the gaze of each clip with real gaze from another moment.
We take the gaze track of another positive clip in the same recording, at least 10\,s apart, and use it in place of the clip's own gaze. Both interventions use only the six test locations recorded at 16\,fps. Of their positives at $\geq$1, 617 have such a clip. The reasoner thus still reads 13 crops of the same size, but they show places the person is not looking at.
With this replaced gaze in both the crops and the tokens, \name does no better than \nogaze (59.0\% vs.\ 60.5\%; $-$1.5 points, 95\% CI [$-$3.8, +0.9]).
The extra tokens, parameters, and computation stay the same as with the recorded gaze, so they do not explain the gain of \name.
The gain comes from crops and gaze tokens placed on what the person looks at.

\onecolumn
\raggedbottom
\section{More Qualitative Results}
\label{app:qual}
This section shows more qualitative results.
\cref{app:qual_ge3} shows clips with three or more objects closer to the hand than the target, \cref{app:qual_ge1} shows clips with one or two closer objects, and \cref{app:qual_words} compares \name with \narr.
In each clip, all models use the same sampling noise. Badges: closest distance (cm) from either predicted wrist to the target's 3D box over 0.5--2\,s. This is not an error to the recorded motion, so 0\,cm does not mean the paths match. Red boxes: hand--object regions to compare.

\subsection{Three or More Closer Objects}
\label{app:qual_ge3}
\begin{figure}[H]
\centering
\includegraphics[width=0.9\linewidth]{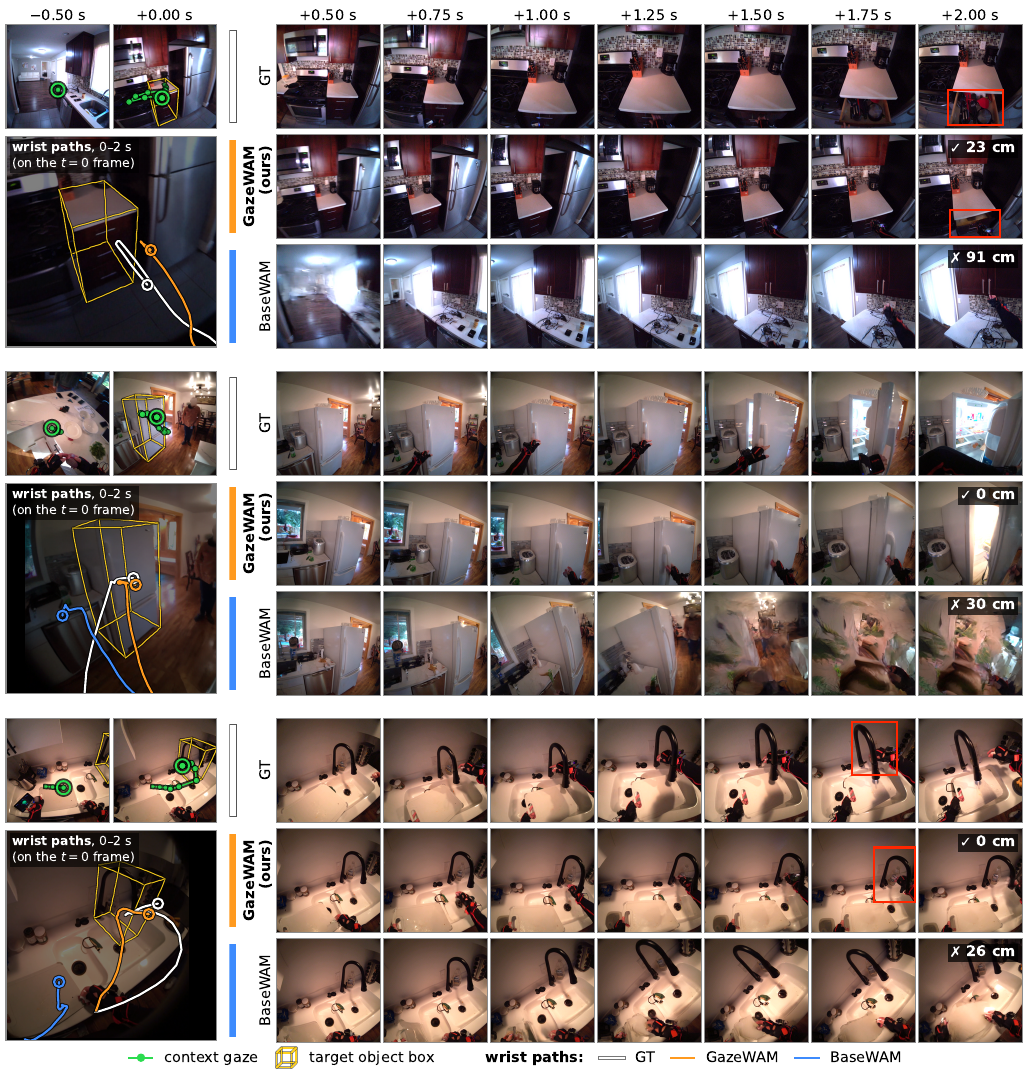}
\caption{\textbf{More qualitative results} (at least three objects closer to the hand than the target, 1/2). Badge values are the minimum distance from either predicted wrist to the target's 3D box over 0.5--2\,s.}
\label{fig:more_ge3_a}
\end{figure}

\begin{figure}[H]
\centering
\includegraphics[width=0.9\linewidth]{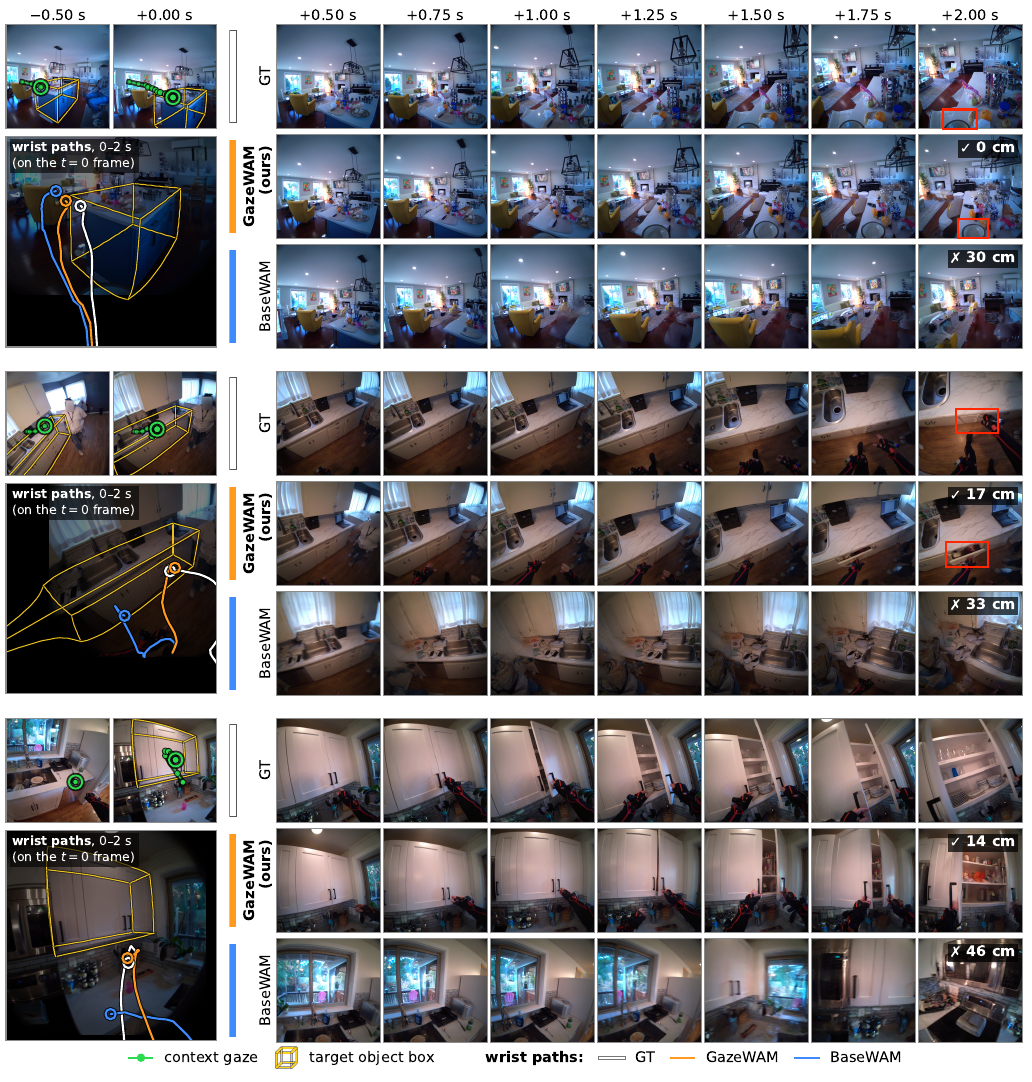}
\caption{\textbf{More qualitative results} (at least three objects closer to the hand than the target, 2/2). Badge values are the minimum distance from either predicted wrist to the target's 3D box over 0.5--2\,s.}
\label{fig:more_ge3_b}
\end{figure}

\cref{fig:more_ge3_a,fig:more_ge3_b} show six test clips with at least three objects closer to the hand than the target.
Here, choosing the object nearest to the hand at $t=0$ would miss the target.
\name follows the gaze to the target, while \nogaze misses it.

\clearpage
\subsection{One or Two Closer Objects}
\label{app:qual_ge1}

\begin{figure}[H]
\centering
\includegraphics[width=\linewidth]{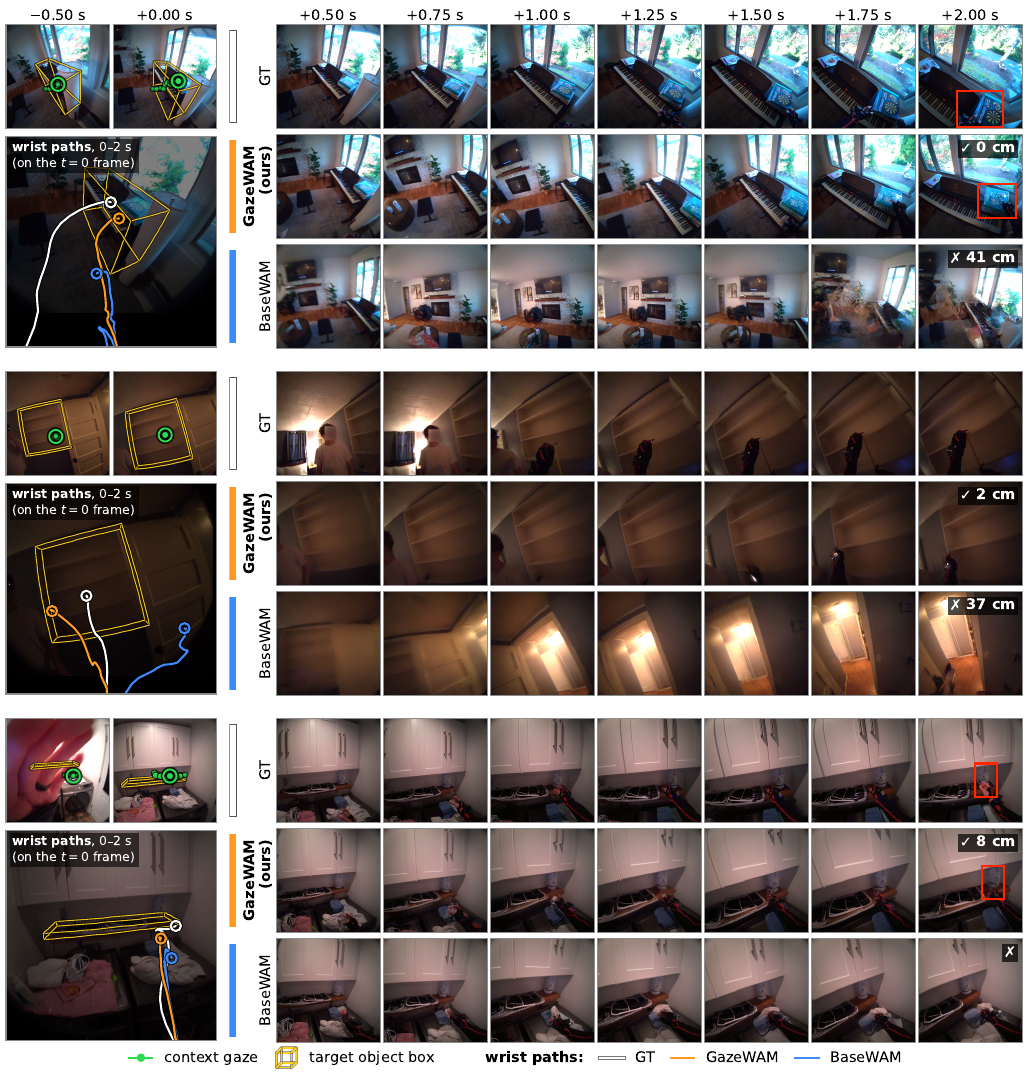}
\caption{\textbf{More qualitative results} (one or two objects closer to the hand than the target, 1/2). Badge values are the minimum distance from either predicted wrist to the target's 3D box over 0.5--2\,s.}
\label{fig:more_ge1_a}
\end{figure}

\begin{figure}[H]
\centering
\includegraphics[width=\linewidth]{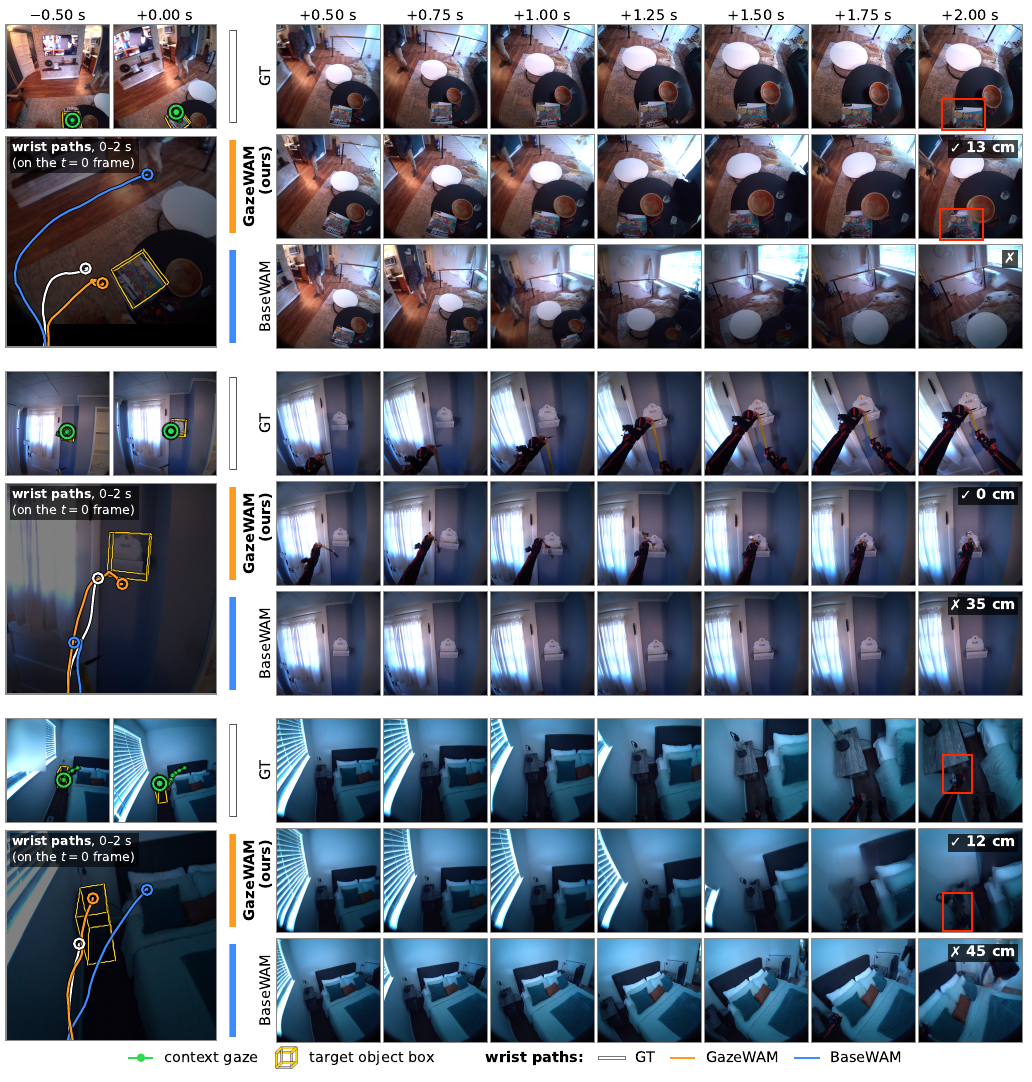}
\caption{\textbf{More qualitative results} (one or two objects closer to the hand than the target, 2/2). Badge values are the minimum distance from either predicted wrist to the target's 3D box over 0.5--2\,s.}
\label{fig:more_ge1_b}
\end{figure}

\cref{fig:more_ge1_a,fig:more_ge1_b} show six test clips with one or two objects closer to the hand than the target. Here, choosing the object nearest to the hand at $t=0$ would miss the target.
\name follows the gaze to the target, while \nogaze misses it.

\clearpage
\subsection{\name versus \narr}
\label{app:qual_words}

\begin{figure}[H]
\centering
\parbox{\linewidth}{\small \narr reads: ``\textit{First-person view of C, the camera wearer. C stands in the living area, steps and bends to pick up a mat. C straightens, holds and fixes a mat, then walks. \textbf{C carries a mat, stops and puts it down.} C bends, picks up a blanket, then turns while holding a blanket.}''}\\[3pt]
\includegraphics[width=\linewidth]{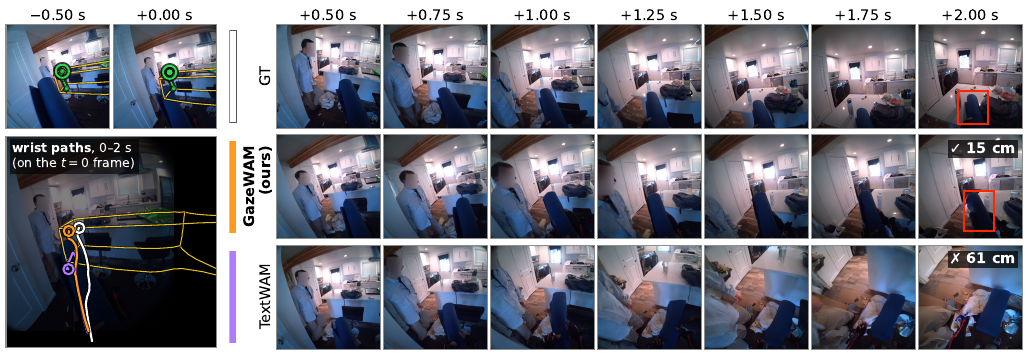}\\[8pt]
\parbox{\linewidth}{\small \narr reads: ``\textit{First-person view of C, the camera wearer. C is standing while holding cabinet doors, then turns and walks. \textbf{C stops walking and turns, then opens a cabinet} and gets a glass.}''}\\[3pt]
\includegraphics[width=\linewidth]{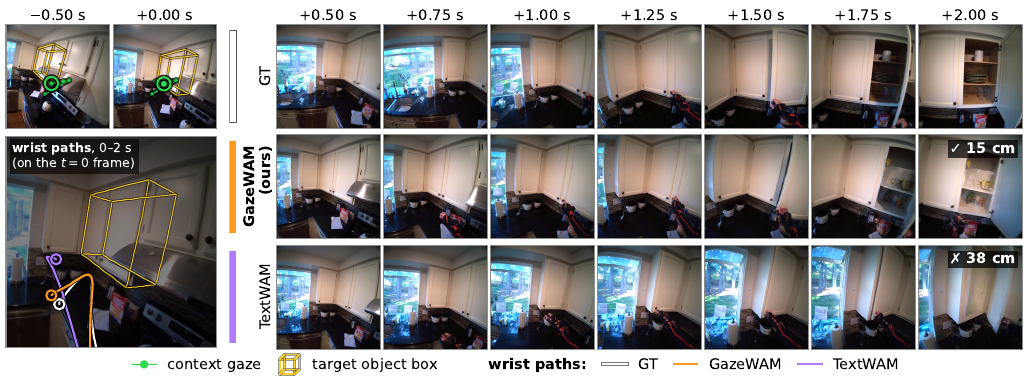}
\caption{\textbf{\name versus \narr} (1/2). Above each clip is the full narration that \narr reads in testing, with the phrase that most directly describes the shown interaction in bold. Both models use the same sampling noise in each clip.}
\label{fig:words_more_a}
\end{figure}

\begin{figure}[H]
\centering
\parbox{\linewidth}{\small \narr reads: ``\textit{First-person view of C, the camera wearer. In the kitchen, C holds a cucumber while she moves a chopping board, \textbf{and then she gets a knife.} C then holds the knife as she steps, and then she tries to turn on a faucet.}''}\\[3pt]
\includegraphics[width=\linewidth]{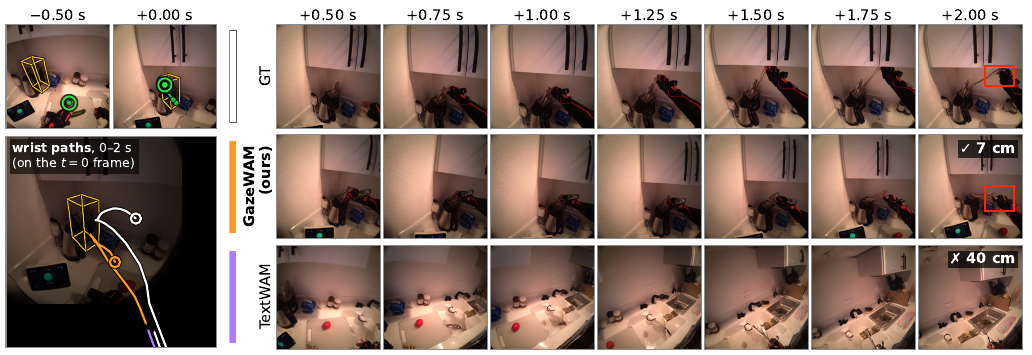}\\[8pt]
\parbox{\linewidth}{\small \narr reads: ``\textit{First-person view of C, the camera wearer. C stands in the bathroom while folding a towel, \textbf{then leans to place it}, and then looks at himself.}''}\\[3pt]
\includegraphics[width=\linewidth]{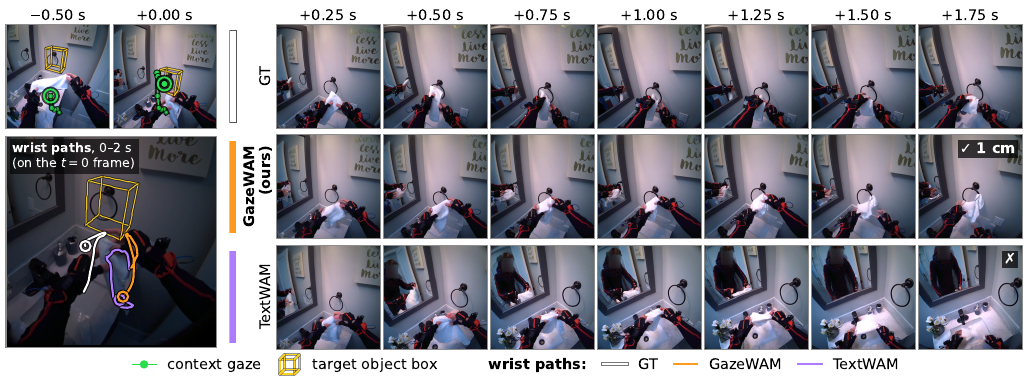}
\caption{\textbf{\name versus \narr} (2/2). Above each clip is the full narration that \narr reads in testing, with the phrase that most directly describes the shown interaction in bold. Both models use the same sampling noise in each clip.}
\label{fig:words_more_b}
\end{figure}

\cref{fig:words_more_a,fig:words_more_b} show further cases where, as in \cref{fig:words}, gaze is more informative than words.
In each clip, the narration describes the action and object category but does not explicitly identify the interaction location or target instance: ``puts it down'' does not say where the mat goes, ``opens a cabinet'' does not say which cabinet, ``gets a knife'' does not say where the knife is, and ``leans to place it'' does not say where the towel goes.
\name reaches the target the person looks at, while \narr goes to another object or place.

\end{document}